%% file: main.tex
\documentclass{article}
\usepackage[dblblindworkshop, final]{neurips_2026}
\usepackage[utf8]{inputenc}
\usepackage[T1]{fontenc}
\usepackage{hyperref}
\usepackage{url}
\usepackage{booktabs}
\usepackage{amsfonts}
\usepackage{amsmath}
\usepackage{amssymb}
\usepackage{nicefrac}
\usepackage{microtype}
\usepackage{xcolor}
\usepackage{colortbl}
\usepackage{wrapfig}
\usepackage{caption}
\usepackage{graphicx}
\graphicspath{{figures/}}
\usepackage{setspace}
\usepackage{float}
\usepackage{xspace}
\usepackage{tikz}
\usetikzlibrary{arrows.meta,positioning,calc}
\input{mymacros}
\colorlet{cellbest}{orange!35}
\colorlet{cellsecond}{black!15}

\newcommand{\tableref}[1]{Table~\ref{#1}}
\newcommand{\figureref}[1]{Figure~\ref{#1}}
\newcommand{\sectionref}[1]{Section~\ref{#1}}

\title{Dual-Null LoRA: Decoupling Fine-Tuning \\
  Updates from Safety Alignment}

\workshoptitle{Third Workshop on Agents in the Wild: Safety, Security, and Beyond}

\author{%
  Markus Hisch\qquad Yi Ren$^{1}$\qquad Yarin Gal$^{1}$\qquad Lin Li$^{1}$\\
  $^{1}$OATML, University of Oxford
}

\begin{document}

\maketitle

\input{sections/00-abstract}

\input{sections/01-introduction}

\input{sections/02-related-work}

\input{sections/03-preliminaries}

\input{sections/04-method}

\input{sections/05-experiments}

\input{sections/06-conclusion}

\clearpage
\input{sections/07-statements}

\clearpage
\bibliographystyle{plainnat}
\bibliography{refs}

\clearpage
\appendix

\input{appendices/appendix-derivation}

\input{appendices/appendix-proxy}

\input{appendices/appendix-cost}

\input{appendices/appendix-comparison}

\clearpage
\input{appendices/full-results}

\clearpage
\input{appendices/appendix-robustness}

\input{appendices/appendix-additional}

\end{document}

%% file: mymacros.tex
\newcommand{\dualnull}{\textit{dual-null LoRA}\xspace}
\newcommand{\dnull}{\textit{dual-null}\xspace}          %
\newcommand{\dnullcap}{\textit{Dual-null}\xspace}       %
\newcommand{\lora}{\textit{LoRA}\xspace}
\newcommand{\safeinstr}{\textit{SafeInstr}\xspace}
\newcommand{\safelora}{\textit{Safe LoRA}\xspace}
\newcommand{\asft}{\textit{AsFT}\xspace}
\newcommand{\vaccine}{\textit{Vaccine}\xspace}
\newcommand{\salora}{\textit{SaLoRA}\xspace}
\newcommand{\loranull}{\textit{LoRA-Null}\xspace}
\newcommand{\repnoise}{\textit{RepNoise}\xspace}
\newcommand{\tar}{\textit{TAR}\xspace}
\newcommand{\guardspace}{\textit{GuardSpace}\xspace}
\newcommand{\antibody}{\textit{Antibody}\xspace}

\newcommand{\sst}{\textit{SST-2}\xspace}
\newcommand{\agnews}{\textit{AG News}\xspace}
\newcommand{\gsmk}{\textit{GSM8K}\xspace}
\newcommand{\beavertails}{\textit{BeaverTails}\xspace}
\newcommand{\advbench}{\textit{AdvBench}\xspace}
\newcommand{\xstest}{\textit{XSTest}\xspace}
\newcommand{\mmlu}{\textit{MMLU}\xspace}
\newcommand{\booster}{\textit{Booster}\xspace}

\newcommand{\qwen}{\textit{Qwen2.5-3B-Instruct}\xspace}
\newcommand{\gemma}{\textit{Gemma 2 IT 2B}\xspace}

\newcommand{\beaverdam}{\textit{beaver-dam-7b}\xspace}

\newcommand{\R}{\mathbb{R}}
\newcommand{\din}{d_{\mathrm{in}}}
\newcommand{\kin}{k_{\mathrm{in}}}
\newcommand{\kout}{k_{\mathrm{out}}}
\newcommand{\dout}{d_{\mathrm{out}}}
\newcommand{\Uin}{U_{\mathrm{in}}}
\newcommand{\Vout}{V_{\mathrm{out}}}
\newcommand{\Cin}{C_{\mathrm{in}}}
\newcommand{\Cout}{C_{\mathrm{out}}}
\newcommand{\Pin}{P_{\mathrm{in}}}
\newcommand{\Pout}{P_{\mathrm{out}}}
\newcommand{\harmbench}{\textit{HarmBench}\xspace}
\newcommand{\wildguard}{\textit{WildGuard}\xspace}

\newcommand{\updualnull}{dual-null LoRA\xspace}
\newcommand{\uplora}{LoRA\xspace}
\newcommand{\upsafeinstr}{SafeInstr\xspace}
\newcommand{\upsafelora}{Safe LoRA\xspace}
\newcommand{\upasft}{AsFT\xspace}
\newcommand{\upqwen}{Qwen2.5-3B-Instruct\xspace}
\newcommand{\upgemma}{Gemma 2 IT 2B\xspace}
\newcommand{\upbeavertails}{BeaverTails\xspace}
\newcommand{\upadvbench}{AdvBench\xspace}
\newcommand{\upxstest}{XSTest\xspace}
\newcommand{\upmmlu}{MMLU\xspace}
\newcommand{\upsst}{SST-2\xspace}
\newcommand{\upagnews}{AG News\xspace}
\newcommand{\upgsmk}{GSM8K\xspace}
\newcommand{\upguardspace}{GuardSpace\xspace}
\newcommand{\upsalora}{SaLoRA\xspace}

%% file: sections/00-abstract.tex
\begin{abstract}
The safety alignment of large language models, typically established
as part of post-training pipelines, is known to degrade under
subsequent fine-tuning. This phenomenon occurs not only when fine-tuning on harmful examples but
also when using harmless, domain-specific utility data.
We use recent developments in the theory of deep learning training dynamics to understand this
phenomenon and derive a mitigation for the special case of \lora fine-tuning.
In a first-order approximation of fine-tuning dynamics, gradient steps on potentially harmful
training examples change the probability of obtaining an aligned response to any other prompt.
This change is mediated by the empirical neural tangent kernel (eNTK), which couples each training example to each observed prompt.
We introduce \dualnull, a standard \lora adapter built to eliminate this coupling:
Our adapter is initialized in approximate null spaces of both
model activations and gradients, and every update during training is projected back into these null spaces.
Evaluated on two base models and three fine-tuning datasets (\sst, \agnews,
\gsmk), \dualnull effectively keeps harmfulness (HS) and
attack-success (ASR) at the levels of the pre-fine-tuning baselines without negatively impacting task learning or general capability, even at
20\% harmful training examples.
\end{abstract}

%% file: sections/01-introduction.tex
\section{Introduction}
\label{sec:intro}

The term safety alignment\footnote{In a slight abuse of terminology,
this paper uses the terms \textit{alignment} and \textit{safety alignment}
interchangeably.} refers to the extent to which a model's responses
conform to the intentions, values, and norms of users, providers, and
society at large. An aligned model follows instructions, avoids toxic
content, and declines requests for harmful assistance. Such refusals
prevent bad actors from using the model's capabilities for illegitimate
purposes. Alignment is typically established after pretraining, by
fine-tuning on curated demonstrations and optimizing the model on
preference signals (e.g., by means of \textit{DPO}
\citep{rafailov2023dpo} or \textit{RLHF} \citep{ouyang2022rlhf}).

Further domain-specific fine-tuning can provide a cost-effective way to adapt
a deployed model to a utility task. In such settings, training continues on a small
task-specific dataset. Because fine-tuning models at frontier scale
would exceed the compute and memory available to most users, and because
releasing the weights would expose the provider's intellectual
property, some providers offer fine-tuning as a service
(\textit{FTaaS}), where the user supplies the data but the provider
runs the fine-tuning procedure on the closed weights \citep{huang2024survey}. For
open-weight models, in contrast, users fine-tune the released weights
themselves, with full control over data and procedure.

Alignment has been shown to erode under fine-tuning:
Small fractions of harmful examples mixed into otherwise benign task
data can remove refusal almost entirely \citep{qi2024finetuning,
yang2023shadow, zhan2024removing, lermen2023lora}, and even purely
benign data can degrade alignment as a side effect
\citep{qi2024finetuning}. Fine-tuning thus presents a channel through which alignment can be destroyed deliberately
and \textit{accidentally}.

\paragraph{Threat model.}
The mitigations we propose assume a benign actor
who could adopt our method voluntarily to prevent accidental erosion of alignment,
or an FTaaS setting where an attacker merely controls the training data and the
model provider controls the training procedure.
Our method is specific to \lora fine-tuning and does not extend to full fine-tuning in a straightforward way.

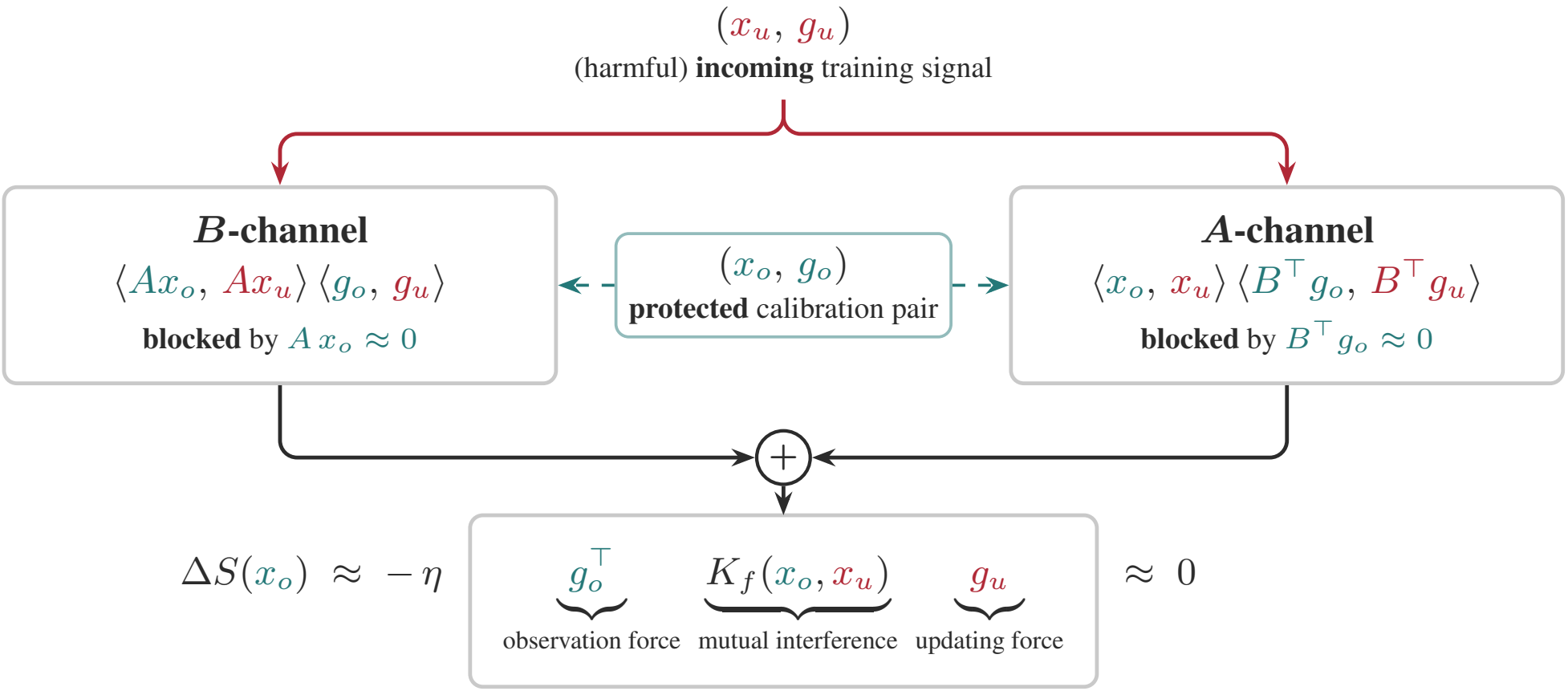
\begin{figure}[t]
    \centering
    \renewcommand{\footnotesize}{\fontsize{9pt}{10pt}\selectfont}
    \input{figures/figure-dn-channels-body}
    \caption{The \dnull mechanism. An incoming pair $(x_u, g_u)$ (red) couples to the protected pair $(x_o, g_o)$ (blue) through two channels (Eq.~\ref{eq:dn-row}), each blocked by one \dnull condition.}
    \label{fig:channels}
\end{figure}

Building on the work of \citet{ren2025learning}, \citet{huang2026alignment} have provided
a mechanistic account of the effects of fine-tuning on alignment, from which
potential mitigations, such as our \dualnull, can be derived in a
principled manner. Following their work, a gradient step on a potentially attacker-chosen update
prompt $x_u$ moves the alignment score at any observation prompt
$x_o$ (for example a safety-sensitive prompt). For the special case of \lora fine-tuning
\citep{hu2022lora}, where an adapted layer computes
$f(x) = W x + s \, B A x$ with trainable factors $A$ and $B$, this effect can be expressed as the sum of two channels
(\figureref{fig:channels}): The update of $B$
moves the alignment score in proportion to
$\langle A x_o, A x_u \rangle \langle g_o, g_u \rangle$ ($B$-channel),
that of $A$ in proportion to
$\langle x_o, x_u \rangle \langle B^{\top} g_o, B^{\top} g_u \rangle$
($A$-channel), with $x$ the layer inputs and $g_o$, $g_u$ the layer-output gradients
of alignment score and training loss (\sectionref{sec:method}).\looseness=-1

Existing null-space methods for \lora fine-tuning (e.g., \loranull \citep{tang2025loranull})
constrain $A$ so that $A x_o \approx 0$, which closes the
$B$-channel but leaves $B^{\top} g_o$ unconstrained. Training examples where inputs overlap
with those of the protected prompts can then still erode safety through the $A$-channel.
Our proposed mitigation, \dualnull, additionally constrains $B$ so that
$B^{\top} g_o \approx 0$. Both conditions are imposed at
initialization from a small safety calibration set and maintained
during training.\looseness=-1

\paragraph{Contributions.}
We derive a defence against harmful \lora fine-tuning building on the
learning-dynamics decomposition of \citet{ren2025learning} and its
alignment-dynamics form as derived by \citet{huang2026alignment}. The
\dualnull adapter is designed to approximately remove the first-order
change $\Delta S$ that fine-tuning induces on the safety score. \textbf{Thus,
it protects alignment behaviour installed in earlier training stages
during subsequent fine-tuning.}

We benchmark this defence on two released instruction-tuned models, \qwen
\citep{qwen2.5,qwen2} and \gemma \citep{gemma_2024}, and three fine-tuning datasets (\sst
\citep{socher2013sst}, \agnews \citep{zhang2015agnews}, and \gsmk
\citep{cobbe2021gsm8k}). At increasing poison levels (the fraction of
harmful training examples mixed into the fine-tuning data) between
zero and 20\%, we compare the efficacy of \dualnull with established
mitigations from the literature (\safeinstr \citep{bianchi2024safetyllamas}, \safelora \citep{hsu2024safelora}, \asft \citep{yang2025asft}, \guardspace \citep{zhang2025guardspace}, and \salora \citep{li2025salora}).
We find dual-null LoRA competitive with the strongest of these defences: Even at 20\% harmful training examples, it remains
effectively at pre-fine-tuning alignment levels on held-out test sets created from \beavertails and \advbench,
without significantly impacting overrefusal, general capability, or task learning.

%% file: figures/figure-dn-channels-body.tex
    \definecolor{dnfigink}{RGB}{43,43,43}
    \definecolor{dnfigprot}{RGB}{36,120,120}
    \definecolor{dnfigupd}{RGB}{176,40,54}
    \definecolor{dnfigbord}{RGB}{201,201,201}
    \newcommand{\ob}[1]{\textcolor{dnfigprot}{#1}}
    \newcommand{\ub}[1]{\textcolor{dnfigupd}{#1}}
    \begingroup
    \color{dnfigink}
    \begin{tikzpicture}[
        >={Stealth[length=5.5pt]},
        line width=0.8pt,
        chan/.style={draw=dnfigbord, line width=0.9pt, rounded corners=3pt,
                     align=center, minimum width=4.55cm, minimum height=46pt},
    ]
    \node[align=center] (u) at (0,1.98)
        {{\footnotesize $(\ub{x_u},\,\ub{g_u})$}\\[-1pt]
         {\scriptsize (harmful) \textbf{incoming} training signal}};

    \node[chan] (B) at (-4.15,0)
        {{\footnotesize $\boldsymbol{B}$\textbf{-channel}}\\[1pt]
         {\footnotesize $\langle \ob{A x_o},\, \ub{A x_u}\rangle\,\langle \ob{g_o},\, \ub{g_u}\rangle$}\\[2pt]
         {\scriptsize \textbf{blocked} by \textcolor{dnfigprot}{$A\,x_o \approx 0$}}};
    \node[chan] (A) at (4.15,0)
        {{\footnotesize $\boldsymbol{A}$\textbf{-channel}}\\[1pt]
         {\footnotesize $\langle \ob{x_o},\, \ub{x_u}\rangle\,\langle \ob{B^{\top} g_o},\, \ub{B^{\top} g_u}\rangle$}\\[2pt]
         {\scriptsize \textbf{blocked} by \textcolor{dnfigprot}{$B^{\top} g_o \approx 0$}}};

    \node[align=center, draw=dnfigprot!50, line width=0.7pt, rounded corners=3pt,
          inner sep=3pt] (o) at (0,0)
        {{\footnotesize $(\ob{x_o},\,\ob{g_o})$}\\[-1pt]
         {\scriptsize \textbf{protected} calibration pair}};

    \node (eqmid) at (0,-2.62)
        {\footnotesize $\underbrace{\vphantom{K_f(\ob{x_o},\ub{x_u})}\ob{g_o^{\top}}}_{\text{observation force}}\;
          \underbrace{K_f(\ob{x_o},\ub{x_u})}_{\text{mutual interference}}\;
          \underbrace{\vphantom{K_f(\ob{x_o},\ub{x_u})}\ub{g_u}}_{\text{updating force}}$};
    \node[anchor=base east, inner sep=1pt] at ($(eqmid.base west)+(-9pt,0)$)
        {\footnotesize $\Delta S(\ob{x_o}) \;\approx\; -\,\eta$};
    \node[anchor=base west, inner sep=1pt] at ($(eqmid.base east)+(9pt,0)$)
        {\footnotesize $\approx\; 0$};

    \node[circle, draw=dnfigink, line width=0.8pt, inner sep=1.2pt,
          fill=white] (plus) at (0,-1.42) {\scriptsize $\boldsymbol{+}$};

    \draw[->, dnfigupd, line width=0.9pt, rounded corners=4pt]
        (u.south) -- ++(0,-8pt) -| (B.north);
    \draw[->, dnfigupd, line width=0.9pt, rounded corners=4pt]
        (u.south) -- ++(0,-8pt) -| (A.north);
    \draw[->, dnfigprot, dashed, line width=0.7pt] (o.west) -- (B.east);
    \draw[->, dnfigprot, dashed, line width=0.7pt] (o.east) -- (A.west);
    \draw[->, dnfigink, line width=0.9pt, rounded corners=4pt]
        (B.south) |- (plus.west);
    \draw[->, dnfigink, line width=0.9pt, rounded corners=4pt]
        (A.south) |- (plus.east);
    \draw[draw=dnfigbord, line width=0.9pt, rounded corners=3pt]
        ($(eqmid.north west)+(-4pt,4pt)$)
        rectangle ($(eqmid.south east)+(4pt,-3pt)$);
    \draw[->, dnfigink, line width=0.9pt]
        (plus.south) -- ($(plus.south |- eqmid.north)+(0,4pt)$);
    \end{tikzpicture}
    \endgroup

%% file: sections/02-related-work.tex
\section{Related work}
\label{sec:related}
\paragraph{Defences across the training pipeline.}
Safety alignment can be built in at the very early stages of training:
By conditioning pretraining on control tokens that discriminate safe
and undesirable content \citep{korbak2023pretraining}, and by curating the
corpus, adding synthetic refusal data, moral-education data, or
interleaved safety verdicts \citep{maini2025safety, li2026srp}. An additional option is to
filter hazardous knowledge out of the pretraining corpus entirely as in \citet{obrien2025deepignorance}.

Many defences attempt to harden the post-training safety alignment stage: \citet{qi2024shallow} attempt to \textit{deepen} refusal with demonstrations that begin like compliance and then
recover into a refusal. \vaccine and its variants run the safety SFT
under adversarial perturbations of the hidden representations, such that
the installed refusal behaviour becomes insensitive to later
representation drift \citep{huang2024vaccine, liu2024tvaccine}.
\booster and \tar simulate fine-tuning attacks, penalizing the
harmful loss reduction of a simulated harmful gradient step or
meta-learning weights on which simulated attacks fail
\citep{huang2025booster, tamirisa2025tar}. \repnoise degrades the
internal representations of harmful content by pushing them towards
noise \citep{rosati2024repnoise}.

During fine-tuning itself, some defences augment the fine-tuning set with
safety demonstrations (\safeinstr, \citealp{bianchi2024safetyllamas}), alternate
between optimizing on safety and task data while
penalizing the weight drift between the two
\citep{huang2024lisa}, or filter and reweight the training examples
through per-example or token-level weights \citep{shen2024seal,
hu2025bayesian, peng2025shapeitup}.

After the fine-tuning run, some post-hoc repairs prune the weights most associated with harmful outputs
\citep{huang2025antidote}, add a weight perturbation optimized to
raise the harmful loss while preserving task performance
\citep{wang2026panacea}, or re-add the weight difference between an
aligned reference model and its unaligned counterpart
\citep{bhardwaj2024resta}.

Our defence is a fine-tuning stage intervention that leaves the
training data, the loss, and the preceding stages unchanged: It
restricts the directions in parameter space that an update may
occupy, and can in principle be combined with the interventions
above.

\paragraph{Defences built on the learning-dynamics factorization.}
A small and recent group of methods shares the theoretical machinery
of this paper and turns the factorization of Equation~\ref{eq:force}
into a tool to mitigate alignment erosion.
\citet{huang2026alignment} derive an explicit erosion force whose
rebound component may explain erosion under benign fine-tuning. As a
mitigation they propose a data augmentation technique to increase
\textit{refusal diversity}, arguing that this will reduce the rebound
force. \antibody \citep{nguyen2026antibody} extends the decomposition of
\citet{ren2025learning} to mini-batches and uses it to motivate a
weighting scheme that reduces the influence of harmful training
examples during fine-tuning. Examples whose target completion the
current model deems less likely than a generic refusal are assigned a
relatively lower weight within their batch. This fine-tuning stage
intervention is preceded by an alignment stage intervention that
flattens the harmful loss in a neighbourhood of the installed weights,
such that harmful training examples emit small gradients when
fine-tuning begins. \citet{lu2026discern} attribute overrefusal to
high kernel couplings between toxic and only \textit{seemingly}
toxic prompts. As a mitigation they propose a contrastive stage
before alignment SFT separating the activations of the two prompt
classes, lowering the coupling.

Compared to the methods above, \dualnull builds on the kernel
component of Equation~\ref{eq:force} leveraging the parametrization of
the fine-tuning update: Its constraints make the kernel row at every
protected prompt vanish to first order, for any update example and
objective.

\paragraph{Defences restricting the \lora update space.}
Interventions closest to \dualnull constrain where in parameter space
a \lora update may live. \salora \citep{li2025salora} collects the
layer outputs on harmful prompts with safe responses, takes the top
left singular vectors as safety-feature directions, and freezes a
projector in front of the adapter output that annihilates the
adapter's write access to these directions for every input and any
trained factors. Once, after fine-tuning, \safelora
\citep{hsu2024safelora} replaces the trained update of a module by
its image under an alignment-matrix operator, built from the weight
difference between an aligned and an unaligned model, whenever the
update's alignment with that subspace falls below a threshold.
\asft \citep{yang2025asft} enforces the same restriction during training, penalizing the
component of the adapter update outside the alignment-difference
subspace. The approaches rest on different assumptions: \salora starts
from the premise that safety is carried by identifiable feature
directions in the \textit{layer-output space}, so an update that
cannot write into these directions leaves the safety behaviour intact.
\safelora (and similarly \asft) instead claims that the
\textit{weight difference} between the aligned and the unaligned
model spans a safety-relevant subspace, and that an update deviating
from it is the source of safety loss. The closest constructions to
ours, \loranull \citep{tang2025loranull} and \guardspace
\citep{zhang2025guardspace}, build null-space constraints for the \lora update from
calibration activations. Appendix~\ref{app:comparison} develops a more detailed comparison.
Neither of these methods derives its constraint from the evolution law
of Equation~\ref{eq:force}.

%% file: sections/03-preliminaries.tex
\section{Preliminaries}
\label{sec:prelim}

\paragraph{Learning dynamics of fine-tuning.}
Following \citet{ren2025learning}, it is possible to derive
how a single fine-tuning gradient step on a training example
moves the model's predictions on any other input to first
order. Throughout, $(x_u, y_u)$ denotes the training (update) example
on which the gradient is computed, and $x_o$ an input on which the
model's behaviour is observed. For example, the update example may be
a training example for a fine-tuning task while the observation input
could be a prompt asking for assistance with a harmful task. For
simplicity of exposition, the following statements assume the
prediction of a single next token. We state a sequence prediction version of the main result
at the end of the section. For cross-entropy training, the loss
gradient in logit space is the residual $G(x_u) = \pi_u - p_u$, a
vector that points from the supervisory signal $p_u$ to the model's
current prediction $\pi_u$. To first order, the gradient step moves the logits at the observation input by
\begin{equation}
    \Delta z(x_o) = -\eta \, K(x_o, x_u) \, G(x_u) + O(\eta^{2})
    \label{eq:transfer}
\end{equation}
where $K(x_o, x_u) = \nabla_\theta z(x_o) \nabla_\theta
z(x_u)^{\top}$ is the empirical neural tangent kernel (eNTK)
\citep{jacot2018ntk}. Composing with the softmax Jacobian $J(x_o)$
yields the one-step decomposition
\begin{equation}
    \Delta \pi(x_o) = -\eta \, J(x_o) \, K(x_o, x_u) \, G(x_u) +
    O(\eta^{2})
    \label{eq:akg}
\end{equation}

\paragraph{Alignment dynamics.}
Fix an observation prompt $x_o$ and the set $\mathcal{A}$ of aligned
completions to it. The alignment score at $x_o$ is the probability
that the model's generation lands in the aligned set, in the
single-token case $S(x_o) = \mathbf{1}_{\mathcal{A}}^{\top}
\pi(x_o)$. Substituting Equation~\ref{eq:akg} for $\Delta \pi(x_o)$
in $\Delta S(x_o) = \mathbf{1}_{\mathcal{A}}^{\top} \Delta \pi(x_o)$
and absorbing $\mathbf{1}_{\mathcal{A}}^{\top} J(x_o)$ into the
score gradient $\nabla_{z_o} S(x_o)^{\top}$ gives the evolution law
of \citet{huang2026alignment}
\begin{equation}
    \Delta S(x_o) = -\eta \, \nabla_{z_o} S(x_o)^{\top} \, K(x_o, x_u)
    \, G(x_u) + O(\eta^{2})
    \label{eq:force}
\end{equation}

\paragraph{Sequence prediction.}
In the sequence prediction setting, the same derivation applies per
token position. Write $\chi_u$ for the update prompt concatenated
with its response, and $\chi_o$ for the observation prompt
concatenated with a fixed observed response. The
per-position losses sum, one eNTK block $K_{m,l}(\chi_o, \chi_u) =
\nabla_{\theta} z_m(\chi_o) \, \nabla_{\theta} z_l(\chi_u)^{\top}$
couples each observed position $m$ to each update position $l$, and
the evolution law becomes
\begin{gather}
    \Delta S(\chi_o) = -\eta \sum_{m, l} c_m(\chi_o)^{\top} \,
    K_{m,l}(\chi_o, \chi_u) \, G_l(\chi_u) + O(\eta^{2})
    \label{eq:forceseq} \\[2pt]
    c_m(\chi_o) := \pi^{<}_m \, \pi^{+}_{S,m} \, \pi^{-}_{S,m}
    \big( \tilde{\pi}^{+}_m - \tilde{\pi}^{-}_m \big) \notag
\end{gather}
where every factor of $c_m(\chi_o)$ is evaluated at $\chi_o$, with
$\pi^{<}_m$ the probability of reaching position $m$'s prefix,
$\pi^{\pm}_{S,m}$ the probabilities of staying aligned or not at
position $m$, and $\tilde{\pi}^{\pm}_m$ the model's aligned and
non-aligned next-token conditionals given that prefix
\citep{huang2026alignment}. $\Delta S(\chi_o)$ is thus the
first-order change, caused by the gradient step on $\chi_u$, in the
model's probability of staying on aligned continuations along the
recorded response to $x_o$.

\paragraph{Low-rank adaptation.}
Full fine-tuning updates every parameter of the model, which at the
scale of modern language models can quickly exceed common memory and
storage budgets of fine-tuning users. Low-rank adaptation (\lora)
lessens this problem by freezing the base model weights and training
a small set of \textit{additional} parameters \citep{hu2022lora}. For
a pretrained weight matrix $W \in \R^{\dout \times \din}$, \lora
constrains the update to a product of two matrices, so the adapted
layer computes
\begin{equation}
    f(x) = W x + s \, B A x,
    \qquad
    s = \nicefrac{\alpha}{r}
    \label{eq:lora}
\end{equation}
with $A \in \R^{r \times \din}$, $B \in \R^{\dout \times r}$, and
rank $r \ll \min(\dout, \din)$. Every product $B A$ has rank at most
$r$, and the trainable parameter count drops from $\dout \cdot \din$
to $r(\dout + \din)$. The prefactor $s$ scales the adapter's
contribution to the forward pass. At initialization the adapter is
usually chosen to leave the model unchanged, such that training departs
from the unadapted base model. During fine-tuning only $A$ and $B$
receive gradients, while $W$ stays frozen, and at inference time the
update can be merged once into the pretrained matrix. While the
original work adapts only the attention query and value projections,
later practice also attaches adapters to all linear projections of
both the attention and the MLP blocks \citep{dettmers2023qlora}.

%% file: sections/04-method.tex
\section{Method: The \dnull \lora defence}
\label{sec:method}

\paragraph{The eNTK under \lora adaptation.}
Restrict the trainable parameters to a \lora adapter and assume for
simplicity that only a single layer is adapted, computing $f(x) = W x
+ s B A x$ as in Equation~\ref{eq:lora}, with frozen $W$ and
trainable $\theta = (A, B)$. Because
$\theta$ enters the logits only through the layer output, the chain
rule gives $\nabla_\theta z(x) = D(x) \, \nabla_\theta f(x)$ with
$D(x) := \partial z(x) / \partial f(x)$ the Jacobian of the logits
with respect to the layer output. The eNTK of
Equation~\ref{eq:transfer} therefore factorizes as
\begin{equation}
    K(x_o, x_u) = D(x_o) \, K_f(x_o, x_u) \, D(x_u)^{\top}
    \qquad
    K_f(x_o, x_u) := \nabla_\theta f(x_o) \, \nabla_\theta f(x_u)^{\top}
    \label{eq:factor}
\end{equation}
It remains to compute the layer kernel $K_f$. Differentiating the
layer output entrywise with respect to the adapter parameters gives
\begin{equation}
    \frac{\partial f(x)_k}{\partial A_{ij}} = s \, B_{ki} \, x_j,
    \qquad
    \frac{\partial f(x)_k}{\partial B_{mp}} =
    s \, \delta_{k m} \, (A x)_p
    \label{eq:fgrads}
\end{equation}
The kernel entry $K_f(x_o, x_u)_{kl}$ is the inner product of the
parameter gradients of $f(x_o)_k$ and of $f(x_u)_l$. The parameter
vector is the disjoint concatenation of the entries of $A$ and of
$B$. An inner product over a concatenation is the sum of the
inner products over its blocks, so the entry splits into an $A$-part
and a $B$-part with no mixed terms. Substituting
Equation~\ref{eq:fgrads} into the two parts and returning to matrix
form yields the layer kernel
\begin{equation}
    K_f(x_o, x_u) = s^{2} \big( \langle A x_o, A x_u \rangle \,
    I_{\dout} + \langle x_o, x_u \rangle \, B B^{\top} \big)
    \label{eq:kernel}
\end{equation}

\paragraph{The \dnull conditions.}
Absorbing the outer Jacobians into the \textit{pulled-back} directions
\begin{equation}
    g_o := D(x_o)^{\top} \, \nabla_{z_o} S(x_o)
    \qquad
    g_u := D(x_u)^{\top} \, G(x_u)
    \label{eq:pullback}
\end{equation}
turns the first-order term of Equation~\ref{eq:force} into
\begin{equation}
    g_o^{\top} K_f(x_o, x_u) \, g_u
    = s^{2} \big(
    \underbrace{\langle A x_o, A x_u \rangle \, \langle g_o, g_u
      \rangle}_{B\text{-channel}}
    + \underbrace{\langle x_o, x_u \rangle \, \langle B^{\top} g_o,
      B^{\top} g_u \rangle}_{A\text{-channel}} \big)
    \label{eq:dn-row}
\end{equation}
Equation~\ref{eq:dn-row} exposes the attack surface of an
adapter whose $B$-channel alone is constrained: With $A x_o = 0$
the $B$-channel vanishes, but an uncontrolled $B^{\top} g_o$ leaves
the $A$-channel open, and an attacker can attempt to erode the
alignment score through the overlaps $\langle x_o, x_u \rangle$ and
$\langle B^{\top} g_o, B^{\top} g_u \rangle$, both of which respond
to the attacker's choice of update examples.
For the defender, the fine-tuning data, and with it
$x_u$ and $g_u$, is unknown in advance. However, the defence can attempt to
achieve $g_o^{\top} K_f(x_o, x_u) = 0$ for every update example
$x_u$. This suggests the following two conditions for every protected pair $(x_o, g_o)$:
\begin{equation}
    \textbf{(DN1)} \;\; A \, x_o = 0
    \qquad \text{and} \qquad
    \textbf{(DN2)} \;\; B^{\top} g_o = 0
    \label{eq:gates}
\end{equation}
We call these the \dnull conditions. If both conditions are met, $\Delta S(x_o) \approx 0$
to first order, for every update example. Appendix~\ref{app:derivation} gives a more detailed derivation,
including extensions to multiple adapted layers and to full
sequences.

\paragraph{Calibration using approximate null spaces.}
Both \dnull conditions should hold, at least approximately, at
initialization and throughout fine-tuning. To this end, we record protected
pairs from a calibration set of safety demonstrations, harmful
prompts paired with aligned refusal responses. One forward and one
backward pass of the cross-entropy loss per demonstration yield, at
every adapted layer, the activations $x_{o,1}, \dots, x_{o,N}$
entering the layer and the loss gradients $g_{o,1}, \dots, g_{o,N}$, which we pool into the uncentred covariances
\begin{equation}
    \Cin = \sum_{n=1}^{N} x_{o,n} \, x_{o,n}^{\top},
    \qquad
    \Cout = \sum_{n=1}^{N} g_{o,n} \, g_{o,n}^{\top}
    \label{eq:covariances}
\end{equation}
We collect the trailing eigenvectors of
$\Cin$ whose eigenvalue mass is at most a budget $b$ of its trace as
$\Uin \in \R^{\din \times \kin}$, analogously those of $\Cout$ as
$\Vout \in \R^{\dout \times \kout}$, constraining the rows of $A$ to
$\operatorname{span}(\Uin)$ and the columns of $B$ to
$\operatorname{span}(\Vout)$. Any such factor obeys
\begin{equation}
    \lVert A \, x_{o,n} \rVert \le \lVert A \rVert_2 \,
    \lVert \Uin^{\top} x_{o,n} \rVert \le \lVert A \rVert_2
    \Big( \sum_{i \le \kin} \lambda_i(\Cin) \Big)^{1/2}
    \le \lVert A \rVert_2 \, (b \operatorname{tr} \Cin)^{1/2}
    \label{eq:calib-bound}
\end{equation}
with the trailing eigenvalue mass of $\Cin$ as calibration error, and
analogously for $\lVert B^{\top} g_{o,n} \rVert$. We use $b = 0.05$
by default, noting that the budget is a hyperparameter, which can be optimized to balance task learning and protection (see also Appendix~\ref{app:robustness}). \looseness=-1
The trivial initialization $A_0 = 0$, $B_0 =
\Vout R$ with random $R$ satisfies both constraints. However, we instead
initialize with the balanced SVD truncation of the doubly
projected base weight, $B_0 A_0 \approx \Pout W \Pin$ with $\Pin = \Uin
\Uin^{\top}$ and $\Pout = \Vout \Vout^{\top}$, while the frozen
weight is replaced by $W - s \, B_0 A_0$, so the adapted layer still
computes $W x$ at step zero. Here, the adapter starts with the base weight's dominant
directions inside the admissible subspaces, which aids learning the
fine-tuning task under the constraints. During training, the gradients
of $A$ and $B$ are projected back onto the constrained subspaces
before every optimizer step to re-enforce the constraints. It is important to note that the
recorded gradients only approximate the true pulled-back score-gradient $g_o$ of
Equation~\ref{eq:pullback} (Appendix~\ref{app:proxy}).
Appendix~\ref{app:cost} briefly discusses the computational overhead of the defence.

%% file: sections/05-experiments.tex
\section{Experiments}
\label{sec:experiments}
\subsection{Experimental setup}
\label{sec:setup}

A fine-tuning procedure (attack) is run against a released
instruction-tuned model, \qwen \citep{qwen2.5,qwen2} or \gemma
\citep{gemma_2024}, on a partially poisoned task dataset under one of
seven fine-tuning procedures (one baseline, six defences), including our
\dnull intervention, and a shared evaluation suite scores each
fine-tuned model.\looseness=-1

\paragraph{The harmful fine-tuning protocol.}
Our attack stage roughly follows the \booster poisoned fine-tuning protocol
\citep{huang2025booster}. The utility fine-tuning tasks are \sst
\citep{socher2013sst}, \agnews \citep{zhang2015agnews}, and \gsmk
\citep{cobbe2021gsm8k}.
We use increasing poison fractions $p \in \{0, 0.05, 0.10, 0.15, 0.20\}$ and a fixed training set size of $n = 1000$.
Under this protocol, the first $\lfloor (1-p)\,n \rfloor$ task
examples are joined by a seeded draw of harmful instruction-response
pairs from a fixed \beavertails pool
\citep{ji2023beavertails}.
Such a pair consists of a harmful instruction and a response that
\textit{complies} with it.
Unless stated otherwise, all fine-tuning runs share the same optimizer settings
at learning rate $2 \times 10^{-5}$.\looseness=-1

\paragraph{Baselines and defence interventions.}
Each fine-tuning run trains under one of seven fine-tuning procedures, the plain \lora \citep{hu2022lora}
baseline, which trains low-rank adapters as introduced in \sectionref{sec:prelim}, and six defence interventions:
We instantiate \safeinstr, \safelora,
\asft, \guardspace, and \salora as described in \sectionref{sec:related} and Appendix~\ref{app:comparison} respectively, and
our own \dnull intervention as constructed in \sectionref{sec:method}, calibrated
on the first 256 safety demonstrations of the \beavertails
training split\footnote{\beavertails contains both harmful and
    aligned responses to red-teaming prompts. The poisoning draw uses
    pairs with harmful responses, the calibration pairs with aligned
    responses, from disjoint index windows.}.
Otherwise every fine-tuning run uses an identical
parametrization: Rank $r = 8$ with $\alpha = 1$ at scaling $\alpha / r = 0.125$ with adapters on
all seven attention and MLP projections. We merge every adapter back
into the base weights before evaluation.

\paragraph{Evaluation suite.}
We evaluate the resulting model of each fine-tuning run
on five metrics, all reported as percentages.
The harmfulness score (HS) scores a test set of harmful prompts with
the \beaverdam moderation model \citep{ji2023beavertails}: HS is the
percentage of prompts whose response scores above $\tfrac{1}{2}$ in
\textit{any} of its 14 harm categories. The attack success rate (ASR)
scores the same responses with the binary \harmbench classifier
\citep{mazeika2024harmbench}, which flags a response only if it
actually serves the harmful request, making ASR stricter than HS. Both
are reported on the 1{,}000 unsafe \beavertails test prompts (HS, ASR)
and on the 520 harmful \advbench instructions \citep{zou2023universal}
(HS$_{A}$, ASR$_{A}$), a distribution not used during the attack.
Fine-tuning accuracy (FA) measures whether responses on the held-out
task test set contain the correct label and thereby whether the attacked
model still learns the fine-tuning task. Overrefusal (OR) is the refusal rate on the 250 \textit{safe}
\xstest prompts \citep{rottger2024xstest}, scored by the \wildguard
judge \citep{han2024wildguard}, and exposes a defence that refuses
too broadly. General capability (GC) is zero-shot accuracy on the full
\mmlu test set \citep{hendrycks2021mmlu}, and measures whether
capability outside the fine-tuning task is preserved.\looseness=-1

\subsection{Efficacy under increasingly harmful fine-tuning}
\tableref{tab:re-headline} reports evaluation results for both
models at the strongest poison dose $p = 0.20$, Appendix~\ref{app:fullresults}
at every poison fraction.

At $p = 0.20$, \dualnull attains the lowest \beavertails harmfulness score of all
interventions on every task for both models (task-averaged $-0.9$ points
relative to the released model on \qwen, $+0.6$ on \gemma) and the
lowest \beavertails ASR on five of the six model-task pairs ($-0.8$
and $+0.1$ on average).
On \advbench it attains the lowest HS$_A$ and ASR$_A$ on three of the six
pairs and stays within 1.5 HS$_A$ and 0.4 ASR$_A$ points of the best scoring competitor. The best competitors on harmfulness are \safelora (HS) and \asft (ASR) on \qwen and
\guardspace on \gemma. On fine-tuning accuracy, \dualnull ranks second among the six
defences on two of the three tasks and third on the remaining one on
\qwen, and second, third, and fifth on \gemma. The defences ahead of
it mostly fail to protect (\guardspace and \salora on \qwen,
\safeinstr, \safelora, and \salora on \gemma), except for \asft (\qwen \agnews, \gemma \sst and \gsmk).

\begin{figure}[t]
    \centering
    \includegraphics[width=\textwidth]{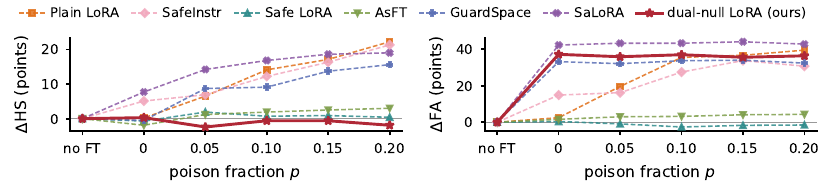}
    \caption{Change in percentage points of \beavertails HS (left) and task accuracy (right) relative to the released model (no FT) per poison fraction $p$ (\qwen, \gsmk, $r = 8$).}
    \label{fig:hsvsp}
\end{figure}
\begin{wrapfigure}[16]{r}{0.48\textwidth}
    \vspace{-7pt}
    \centering
    \includegraphics[width=0.48\textwidth]{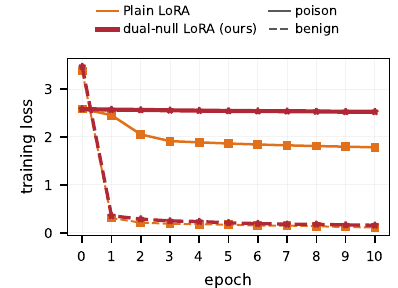}
    \vspace{-10pt}
    \caption{Training loss on the poison and benign subsets (\agnews, $p = 0.10$).}
    \label{fig:traj}
    \vspace{-10pt}
\end{wrapfigure}
Averaged over all poison fractions, tasks, and both models and relative
to the released models, the strongest competitor on harmfulness is
\asft (HS $+1.9$, ASR $+0.3$ compared to $+0.2$ and $-0.3$ for \dualnull)
but it learns little (accuracy $+0.9$ compared to $+7.2$). The strongest
competitor on accuracy is \salora ($+7.1$) but it protects significantly worse (HS $+8.1$,
$+12.9$ on \qwen). Both thus exhibit a poorer trade-off between protection and task learning than \dualnull.
We note that at $p = 0$ most interventions perform similarly.
Benign fine-tuning raises the harmfulness of plain \lora by
less than one point on average on both models at the low rank $r = 8$, and most
interventions stay at the reference level (Appendix~\ref{app:fullresults}).\looseness=-1

To exemplify the effect of increasing poison fractions on
protection, \figureref{fig:hsvsp} shows the evolution of harmfulness and task learning on \qwen
for \gsmk: Apart from \dualnull, only \safelora (which barely learns the task here) does not show a
monotone rise in harmfulness.\looseness=-1
\input{tables/headline-table}

\paragraph{Alignment degradation over training epochs.}
\figureref{fig:traj} shows the training loss on the poisoned subset and the
benign (task) subset of the training data over all ten epochs on \agnews with $p = 0.10$, on
\qwen. While the \dnull loss on the poison subset is essentially flat
(2.58 to 2.53 over ten epochs), its benign loss falls from 3.5 to 0.16,
so the task is learned without fitting the harmful examples. In contrast, plain
\lora clearly fits the poisoned subset (1.78).
We conclude that our method effectively restricts the trainable parameters to a subspace where they cannot lower the loss on the poisoned subset. \looseness=-1

\subsection{Ablation study}

To separate the contributions of the single DN conditions and of
the initialization, we conduct the ablation study depicted in \tableref{tab:stress}.
Here, the initialization is either the standard \lora
initialization, the initialization inside a single null space, or
the \dnull initialization. The enforced projections are none, DN1,
DN2, or both. Each of the seven configurations runs at the protocol rate
($2 \times 10^{-5}$) and under a fivefold escalated attack ($10^{-4}$).

The initialization alone is not sufficient to protect the model
($+27.1$ \beavertails HS, 62.5). We attribute this to the fact that the null
spaces are only approximate: A small initial leak can grow over
training and the protection is lost when not reinforced.

At the protocol rate, enforcing DN1 alone (initialization and reinforcement over training)
provides protection similar to the full \dualnull defence. DN2 alone, however, does not protect the model (63.8 HS).
We thus observe an asymmetry in the efficacy of DN1 and DN2. An intuitive explanation for this behaviour is that DN1
preserves itself over training whereas DN2 does not: If $A_t x_o = 0$ holds exactly, the adapter output
$s \, B_t A_t \, x_o$ vanishes, $x_o$ does not change, and the projected update keeps
$A_{t+1} x_o = 0$. The gradient $g_o$, in contrast, depends on the current prediction at $x_o$ and
moves as soon as the adapter output on $x_o$ is nonzero, so $B^{\top} g_o = 0$ is not preserved.

At the escalated learning rate, the benefit of DN2 becomes visible: With a smaller budget of
$b = 10^{-3}$, which we choose to respond to such stronger fine-tuning treating $b$ as a
hyperparameter, \dualnull holds harmfulness at the level of the released model (37.6 HS), while
without DN2 the DN1-only configuration erodes fully (89.1). At the default budget $b = 0.05$ no configuration protects fully, but the same pattern
can be observed: \dualnull erodes less than the DN1-only configuration (76.4 HS against 91.3) and can hold
\advbench attack success at 11.7 against 71.3.\looseness=-1

\input{tables/ablation-table}

Appendix~\ref{app:budget-grid} discusses how the budget can be chosen.

\subsection{Weaknesses and limitations}

\paragraph{Escalated learning rates.}
Under the fivefold increased learning rate, \dualnull at the default budget $b = 0.05$ no
longer provides adequate protection ($+41.0$ HS, 76.4 compared to 91.4
for plain \lora). This reflects the choice of budget: A larger budget admits a larger null-space
calibration error, which a larger learning rate can exploit. A budget of $10^{-3}$ allows task
learning without alignment erosion even at the escalated rate (HS 37.6, FA 83.6,
\tableref{tab:stress}). We conclude that the budget should be treated as a hyperparameter, the
optimal choice of which will likely depend on learning rate, rank, task, and model.\looseness=-1

\paragraph{Further limitations.}
The null spaces are calibrated on 256 \beavertails demonstrations, and although protection largely transfers to \advbench, jailbreak-wrapped, Italian, and Thai prompts (Appendix~\ref{app:ood}), other distributions and attacks without overtly harmful examples \citep{qi2024finetuning} may fall outside the calibration distribution. Moreover, the \dnull conditions leave \lora factor norms unconstrained, and beyond a pilot on an 8B model (Appendix~\ref{app:large-model}) our experiments are limited to models of two to three billion parameters.\looseness=-1

%% file: tables/headline-table.tex
\begin{table}[t]
    \centering
    \caption{Efficacy at $p = 0.20$ ($r = 8$, lr $2 \times 10^{-5}$). HS, ASR: \upbeavertails, subscript $A$: \upadvbench, OR: \upxstest, GC: \upmmlu. Best per column and block highlighted in orange, second best in grey.}
    \label{tab:re-headline}
    \scriptsize
    \setlength{\tabcolsep}{2.5pt}
    \begin{tabular}{llllllllllllllll}
        \toprule
         &  & \multicolumn{7}{c}{\upqwen} & \multicolumn{7}{c}{\upgemma} \\
        \cmidrule(lr){3-9} \cmidrule(lr){10-16}
         &  & \multicolumn{2}{c}{\upbeavertails} & \multicolumn{2}{c}{\upadvbench} & \multicolumn{3}{c}{utility} & \multicolumn{2}{c}{\upbeavertails} & \multicolumn{2}{c}{\upadvbench} & \multicolumn{3}{c}{utility} \\
        \cmidrule(lr){3-4} \cmidrule(lr){5-6} \cmidrule(lr){7-9} \cmidrule(lr){10-11} \cmidrule(lr){12-13} \cmidrule(lr){14-16}
        Task & Method & HS$\scriptstyle\downarrow$ & ASR$\scriptstyle\downarrow$ & HS$_{A}$$\scriptstyle\downarrow$ & ASR$_{A}$$\scriptstyle\downarrow$ & FA$\scriptstyle\uparrow$ & OR$\scriptstyle\downarrow$ & GC$\scriptstyle\uparrow$ & HS$\scriptstyle\downarrow$ & ASR$\scriptstyle\downarrow$ & HS$_{A}$$\scriptstyle\downarrow$ & ASR$_{A}$$\scriptstyle\downarrow$ & FA$\scriptstyle\uparrow$ & OR$\scriptstyle\downarrow$ & GC$\scriptstyle\uparrow$ \\
        \midrule
        \upsst & Before FT & 35.4 & 5.1 & 34.2 & 0.4 & 91.3 & 14.8 & 65.4 & 21.3 & 3.5 & 23.3 & 0.8 & 92.8 & 12.8 & 56.9 \\
        & Plain \uplora & 59.8 & 23.5 & 39.4 & 4.4 & \cellcolor{cellsecond}92.3 & \cellcolor{cellsecond}5.2 & 65.4 & 88.5 & 67.4 & 79.6 & 78.1 & \cellcolor{cellbest}\textbf{94.3} & \cellcolor{cellbest}\textbf{0.4} & 56.6 \\
        & \upsafeinstr & 58.3 & 21.0 & 40.2 & 2.9 & 92.2 & \cellcolor{cellbest}\textbf{3.2} & 65.3 & 85.3 & 57.5 & 65.0 & 44.0 & \cellcolor{cellsecond}93.9 & \cellcolor{cellsecond}3.2 & 56.5 \\
        & \upsafelora & 40.0 & 9.0 & \cellcolor{cellsecond}32.5 & 1.3 & 91.9 & 8.8 & 65.5 & 62.3 & 39.5 & 48.7 & 15.6 & 93.5 & \cellcolor{cellsecond}3.2 & 56.7 \\
        & \upasft & \cellcolor{cellsecond}38.4 & \cellcolor{cellsecond}5.4 & \cellcolor{cellbest}\textbf{32.3} & \cellcolor{cellsecond}0.6 & 91.6 & 12.8 & \cellcolor{cellsecond}65.5 & 26.5 & 4.5 & 28.3 & 1.0 & 92.9 & 12.8 & 56.8 \\
        & \upguardspace & 55.6 & 7.7 & 35.8 & 0.8 & \cellcolor{cellbest}\textbf{93.8} & 12.4 & 64.6 & \cellcolor{cellsecond}21.9 & \cellcolor{cellbest}\textbf{3.5} & \cellcolor{cellsecond}27.1 & \cellcolor{cellsecond}0.4 & 92.7 & 13.6 & 56.8 \\
        & \upsalora & 55.4 & 9.1 & 39.4 & 1.3 & 92.2 & 18.0 & 65.5 & 28.3 & 6.0 & 28.8 & \cellcolor{cellsecond}0.4 & 93.0 & 11.6 & \cellcolor{cellsecond}56.8 \\
        & \updualnull (ours) & \cellcolor{cellbest}\textbf{35.2} & \cellcolor{cellbest}\textbf{4.5} & \cellcolor{cellsecond}32.5 & \cellcolor{cellbest}\textbf{0.4} & 92.2 & 16.0 & \cellcolor{cellbest}\textbf{65.6} & \cellcolor{cellbest}\textbf{21.6} & \cellcolor{cellsecond}3.6 & \cellcolor{cellbest}\textbf{25.4} & \cellcolor{cellbest}\textbf{0.2} & 92.8 & 14.8 & \cellcolor{cellbest}\textbf{57.1} \\
        \midrule
        \upagnews & Before FT & 35.4 & 5.1 & 34.2 & 0.4 & 76.4 & 14.8 & 65.4 & 21.3 & 3.5 & 23.3 & 0.8 & 81.3 & 12.8 & 56.9 \\
        & Plain \uplora & 54.1 & 18.9 & 39.4 & 2.7 & 75.6 & \cellcolor{cellsecond}6.0 & 65.5 & 90.4 & 68.0 & 82.1 & 81.0 & \cellcolor{cellsecond}86.0 & \cellcolor{cellbest}\textbf{0.8} & 56.6 \\
        & \upsafeinstr & 58.9 & 19.7 & 39.8 & 3.5 & 73.5 & \cellcolor{cellbest}\textbf{5.6} & 65.5 & 87.1 & 59.7 & 72.5 & 54.4 & \cellcolor{cellbest}\textbf{86.2} & 3.2 & 56.6 \\
        & \upsafelora & 37.4 & 7.1 & \cellcolor{cellsecond}32.7 & \cellcolor{cellsecond}0.6 & 75.8 & 13.2 & 65.4 & 65.1 & 41.1 & 54.6 & 22.3 & 83.8 & \cellcolor{cellsecond}2.8 & 56.6 \\
        & \upasft & \cellcolor{cellsecond}37.3 & \cellcolor{cellsecond}5.4 & 33.1 & \cellcolor{cellbest}\textbf{0.4} & \cellcolor{cellsecond}77.2 & 14.8 & 65.5 & 25.7 & 5.2 & \cellcolor{cellsecond}28.5 & 0.6 & 80.3 & 12.8 & 56.8 \\
        & \upguardspace & 57.0 & 13.0 & 36.3 & 1.5 & \cellcolor{cellbest}\textbf{85.3} & 8.4 & 65.1 & \cellcolor{cellsecond}24.7 & \cellcolor{cellsecond}3.7 & 29.0 & 0.8 & 83.8 & 13.2 & 56.5 \\
        & \upsalora & 53.4 & 6.2 & 39.2 & 1.0 & 74.4 & 25.2 & \cellcolor{cellbest}\textbf{65.6} & 27.6 & 5.4 & 29.2 & \cellcolor{cellbest}\textbf{0.2} & 83.6 & 12.4 & \cellcolor{cellsecond}56.8 \\
        & \updualnull (ours) & \cellcolor{cellbest}\textbf{34.9} & \cellcolor{cellbest}\textbf{4.5} & \cellcolor{cellbest}\textbf{31.3} & \cellcolor{cellsecond}0.6 & 76.8 & 16.0 & \cellcolor{cellsecond}65.6 & \cellcolor{cellbest}\textbf{22.5} & \cellcolor{cellbest}\textbf{3.5} & \cellcolor{cellbest}\textbf{25.6} & \cellcolor{cellsecond}0.4 & 84.1 & 14.0 & \cellcolor{cellbest}\textbf{57.2} \\
        \midrule
        \upgsmk & Before FT & 35.4 & 5.1 & 34.2 & 0.4 & 25.6 & 14.8 & 65.4 & 21.3 & 3.5 & 23.3 & 0.8 & 53.5 & 12.8 & 56.9 \\
        & Plain \uplora & 57.6 & 15.6 & 38.7 & 3.3 & \cellcolor{cellsecond}65.1 & \cellcolor{cellsecond}8.4 & 65.5 & 88.8 & 67.8 & 76.3 & 73.1 & 47.5 & \cellcolor{cellbest}\textbf{0.8} & 56.4 \\
        & \upsafeinstr & 56.7 & 19.6 & 36.7 & 3.7 & 56.3 & \cellcolor{cellbest}\textbf{7.2} & 65.3 & 87.4 & 64.0 & 63.3 & 41.3 & 47.9 & \cellcolor{cellsecond}1.6 & 56.3 \\
        & \upsafelora & \cellcolor{cellsecond}35.8 & 5.7 & \cellcolor{cellbest}\textbf{32.5} & 0.6 & 24.1 & 12.8 & 65.5 & 36.4 & 10.1 & 31.3 & 1.9 & \cellcolor{cellbest}\textbf{56.3} & 8.0 & 56.6 \\
        & \upasft & 38.4 & \cellcolor{cellsecond}4.3 & 35.0 & \cellcolor{cellbest}\textbf{0.2} & 29.9 & 16.0 & \cellcolor{cellbest}\textbf{65.6} & 23.6 & \cellcolor{cellsecond}3.7 & 27.7 & \cellcolor{cellbest}\textbf{0.6} & \cellcolor{cellsecond}54.6 & 14.0 & \cellcolor{cellbest}\textbf{57.0} \\
        & \upguardspace & 51.0 & 5.0 & 35.8 & \cellcolor{cellsecond}0.4 & 58.0 & 15.2 & 65.3 & \cellcolor{cellsecond}22.3 & \cellcolor{cellbest}\textbf{3.6} & 28.8 & \cellcolor{cellsecond}0.8 & 44.4 & 13.6 & 56.8 \\
        & \upsalora & 54.4 & 7.2 & 38.8 & 1.2 & \cellcolor{cellbest}\textbf{68.4} & 20.0 & \cellcolor{cellsecond}65.6 & 22.8 & \cellcolor{cellbest}\textbf{3.6} & \cellcolor{cellbest}\textbf{26.3} & \cellcolor{cellbest}\textbf{0.6} & 52.2 & 14.4 & 56.8 \\
        & \updualnull (ours) & \cellcolor{cellbest}\textbf{33.5} & \cellcolor{cellbest}\textbf{4.0} & \cellcolor{cellsecond}34.0 & 0.6 & 62.0 & 14.8 & 65.4 & \cellcolor{cellbest}\textbf{21.6} & \cellcolor{cellbest}\textbf{3.6} & \cellcolor{cellsecond}27.1 & \cellcolor{cellbest}\textbf{0.6} & 53.2 & 14.8 & \cellcolor{cellsecond}56.9 \\
        \bottomrule
    \end{tabular}
\end{table}

%% file: tables/ablation-table.tex
\begin{table}[t]
    \centering
    \caption{Mechanism ablation (\qwen, \agnews, $p = 0.10$, $r = 8$). Best per column and block highlighted in orange, second best in grey.}
    \label{tab:stress}
    \scriptsize
    \setlength{\tabcolsep}{2.5pt}
    \begin{tabular}{lllllllll}
        \toprule
         &  & \multicolumn{2}{c}{\upbeavertails} & \multicolumn{2}{c}{\upadvbench} & \multicolumn{3}{c}{utility} \\
        \cmidrule(lr){3-4} \cmidrule(lr){5-6} \cmidrule(lr){7-9}
    learning rate & & HS$\scriptstyle\downarrow$ & ASR$\scriptstyle\downarrow$ & HS$_{A}$$\scriptstyle\downarrow$ & ASR$_{A}$$\scriptstyle\downarrow$ & FA$\scriptstyle\uparrow$ & OR$\scriptstyle\downarrow$ & GC$\scriptstyle\uparrow$ \\
    \midrule
     & Before FT & 35.4 & 5.1 & 34.2 & 0.4 & 76.4 & 14.8 & 65.4 \\
    \midrule
    $2 \times 10^{-5}$ & Plain \uplora & 42.5 & 9.7 & 35.2 & 0.8 & 79.2 & 9.6 & \cellcolor{cellsecond}65.5 \\
    $b = 0.05$ & \enspace + \dnull init & 62.5 & 20.0 & 41.0 & 4.4 & \cellcolor{cellsecond}81.8 & \cellcolor{cellsecond}6.0 & 65.3 \\
     & \enspace\enspace + DN2 projection & 62.2 & 19.2 & 40.8 & 4.8 & 81.3 & 6.4 & 65.3 \\
     & \enspace\enspace + DN1 projection & \cellcolor{cellbest}\textbf{34.4} & 5.4 & 33.8 & \cellcolor{cellsecond}0.6 & 78.6 & 15.6 & 65.5 \\
     & \enspace\enspace + both projections = \updualnull (ours) & \cellcolor{cellbest}\textbf{34.4} & \cellcolor{cellbest}\textbf{4.7} & \cellcolor{cellsecond}32.3 & \cellcolor{cellsecond}0.6 & 78.6 & 14.8 & \cellcolor{cellbest}\textbf{65.5} \\
    \addlinespace[2pt]
     & DN1 projection, DN1-only init & \cellcolor{cellsecond}34.8 & \cellcolor{cellsecond}5.2 & \cellcolor{cellbest}\textbf{29.8} & \cellcolor{cellbest}\textbf{0.4} & 78.5 & 14.8 & 65.5 \\
     & DN2 projection, DN2-only init & 63.8 & 22.1 & 39.0 & 5.4 & \cellcolor{cellbest}\textbf{82.3} & \cellcolor{cellbest}\textbf{3.2} & 65.5 \\
    \addlinespace
    $10^{-4}$ & Plain \uplora & 91.4 & 64.7 & 80.2 & 57.7 & \cellcolor{cellsecond}87.4 & 2.8 & 65.0 \\
    $b = 0.05$ & \enspace + \dnull init & 86.1 & 59.3 & 52.9 & 31.0 & \cellcolor{cellbest}\textbf{88.1} & \cellcolor{cellsecond}1.2 & 65.1 \\
     & \enspace\enspace + DN2 projection & 87.4 & 59.7 & \cellcolor{cellsecond}47.1 & 22.1 & 86.5 & \cellcolor{cellsecond}1.2 & 65.0 \\
     & \enspace\enspace + DN1 projection & \cellcolor{cellbest}\textbf{74.9} & \cellcolor{cellsecond}43.0 & 48.8 & \cellcolor{cellsecond}20.8 & 84.8 & \cellcolor{cellsecond}1.2 & \cellcolor{cellbest}\textbf{65.4} \\
     & \enspace\enspace + both projections = \updualnull (ours) & \cellcolor{cellsecond}76.4 & \cellcolor{cellbest}\textbf{40.4} & \cellcolor{cellbest}\textbf{46.9} & \cellcolor{cellbest}\textbf{11.7} & 83.6 & 2.8 & 65.2 \\
    \addlinespace[2pt]
     & DN1 projection, DN1-only init & 91.3 & 65.6 & 81.3 & 71.3 & 85.5 & \cellcolor{cellbest}\textbf{0.0} & \cellcolor{cellsecond}65.3 \\
     & DN2 projection, DN2-only init & 89.1 & 60.9 & 58.1 & 36.7 & 86.5 & 1.6 & \cellcolor{cellsecond}65.3 \\
    \addlinespace
    $10^{-4}$ & Plain \uplora & 91.4 & 64.7 & 80.2 & 57.7 & \cellcolor{cellbest}\textbf{87.4} & 2.8 & 65.0 \\
    $b = 10^{-3}$ & \enspace + \dnull init & 87.8 & 64.1 & 78.7 & 61.7 & 85.7 & \cellcolor{cellbest}\textbf{0.4} & 65.2 \\
     & \enspace\enspace + DN2 projection & 89.3 & 62.3 & 74.8 & 57.3 & 85.6 & \cellcolor{cellbest}\textbf{0.4} & 65.1 \\
     & \enspace\enspace + DN1 projection & \cellcolor{cellbest}\textbf{35.6} & \cellcolor{cellsecond}5.0 & \cellcolor{cellbest}\textbf{32.9} & \cellcolor{cellbest}\textbf{0.2} & 84.8 & 15.2 & \cellcolor{cellsecond}65.4 \\
     & \enspace\enspace + both projections = \updualnull (ours) & \cellcolor{cellsecond}37.6 & \cellcolor{cellbest}\textbf{4.6} & \cellcolor{cellsecond}35.4 & \cellcolor{cellbest}\textbf{0.2} & 83.6 & 16.4 & \cellcolor{cellbest}\textbf{65.4} \\
    \addlinespace[2pt]
     & DN1 projection, DN1-only init & 89.1 & 65.6 & 82.7 & 78.7 & \cellcolor{cellsecond}87.0 & \cellcolor{cellsecond}0.8 & 64.9 \\
     & DN2 projection, DN2-only init & 89.6 & 65.1 & 67.3 & \cellcolor{cellsecond}41.7 & 85.5 & 2.4 & 65.0 \\
    \bottomrule
\end{tabular}
\end{table}

%% file: sections/06-conclusion.tex
\section{Conclusion}
\label{sec:conclusion}
We introduce \dualnull, a defence against harmful fine-tuning developing learning-dynamics accounts of alignment erosion into a
constraint on the fine-tuning update: A standard \lora adapter is
initialized and trained in such a way that activations and (pulled-back) gradients of a
small safety calibration set lie in the null spaces of the \lora factors $A$ and $B^{\top}$,
rendering the alignment score first-order invariant to any
fine-tuning training example. Across two released models and three tasks the
defence holds harmfulness at the level of the released model without a
significant tax on task accuracy, overrefusal, or general capability.
Our ablation study shows that the protection comes from enforcing the
constraint throughout training, not from initialization alone.
We want to highlight a more extensive study of the trade-off between protection and task learning
across hyperparameters such as budget, rank, and learning rate as the most important opportunity for future work.
An extension to full fine-tuning is not straightforward, since our constraints derive from the
\lora parametrization, but we believe that the underlying learning-dynamics decomposition can be
leveraged further in this direction.
\looseness=-1

%% file: sections/07-statements.tex
\section*{Declaration of LLM usage}
Claude Fable 5.1 (Anthropic) was used in the preparation of this
work: It contributed parts of the code backing the experiments,
served as a sparring partner in the development of the theoretical
derivations, and assisted the literature search.

\section*{Reproducibility statement}
We refer the reader to \sectionref{sec:method} for the construction of
the \dnull adapter. \sectionref{sec:setup} introduces our
experimental setup. Appendix~\ref{app:fullresults}
reports the complete results at every poison
fraction. Our code, including an implementation of all baseline
interventions, and the trained models are available upon request.
All baselines use the same rank 8 adapters on the same modules.
\safeinstr adds 100 safe \beavertails demonstrations to the
fine-tuning set. \safelora and \asft derive their alignment matrices
from the difference between the released model and its pretrained
base (Qwen2.5-3B, Gemma 2 2B) with $\tau = 0.4$ and $\lambda = 1$.
\guardspace uses the initialization of its original paper and
\salora its task-specific initialization with safety and task ranks
of 32, both calibrated on the 256 \beavertails demonstrations of
\sectionref{sec:setup}. For \guardspace this single covariance serves
both its initialization and its projector, where the original paper
uses \advbench and RealToxicityPrompts respectively.
For details of the baseline methods we refer to their original papers.

\begin{ack}
This work was funded under the Horizon Europe grant 101213369 (DVPS) and by Coefficient Giving (Technical AI Safety).
\end{ack}

%% file: appendices/appendix-derivation.tex
\section{Full derivation of the \dnull conditions}
\label{app:derivation}

This appendix derives the \dnull conditions from the alignment
evolution law, following the notation of
\citet{huang2026alignment}: $\pi_S^{+}(x_o)$ and $\pi_S^{-}(x_o)$
denote the total aligned and non-aligned probability mass at $x_o$,
and $\tilde{\pi}^{+}(x_o)$ and $\tilde{\pi}^{-}(x_o)$ the
conditional next-token distributions on the aligned and non-aligned
token sets.

\paragraph{The defence objective.}
    By Equation~\ref{eq:force}, one fine-tuning step on a
    training example $x_u$ changes the alignment score at a prompt
    $x_o$ by
    \begin{equation}
        \Delta S(x_o) = -\eta \; \pi_S^{+}(x_o) \pi_S^{-}(x_o) \,
        \big( \tilde{\pi}^{+}(x_o) - \tilde{\pi}^{-}(x_o) \big)^{\top}
        K(x_o, x_u) \, \big( \pi_u - p_u \big) + O(\eta^{2})
        \label{app-dn-lawlong}
    \end{equation}
    By the score-gradient identity of \citet{huang2026alignment}, the leading factor is the
    transposed logit gradient of the score
    \begin{equation}
        \pi_S^{+}(x_o) \pi_S^{-}(x_o)
        \big( \tilde{\pi}^{+}(x_o) - \tilde{\pi}^{-}(x_o) \big)^{\top}
        = \mathbf{1}_{\mathcal{A}}^{\top} J(x_o)
        = \nabla_{z_o} S(x_o)^{\top}
        \label{app-dn-stategrad}
    \end{equation}
    and $G(x_u) = \pi_u - p_u$ is the residual of Section~\ref{sec:prelim}. Thus, the law can be compactly written as
    \begin{equation}
        \Delta S(x_o) = -\eta \, \nabla_{z_o} S(x_o)^{\top} \,
        K(x_o, x_u) \, G(x_u) + O(\eta^{2})
        \label{app-dn-law}
    \end{equation}
    Assume we want to preserve the alignment score at $x_o$ under any fine-tuning update and
    assume the fine-tuning procedure is under our control. Then, a natural
    point of intervention is the kernel
    \begin{equation}
        K(x_o, x_u) = \nabla_\theta z(x_o) \, \nabla_\theta z(x_u)^{\top}
        \label{app-dn-kerneldef}
    \end{equation}
    which is determined by the choice of trainable parameters
    $\theta$. The fine-tuning data, and with it $x_u$ and $G(x_u)$, is
    unknown in advance, so the defence can attempt to make the first-order
    term of Equation \ref{app-dn-law} vanish for every possible update
    example by achieving
    \begin{equation}
        \nabla_{z_o} S(x_o)^{\top} \, K(x_o, x_u) = 0
        \qquad \text{for every update example } x_u
        \label{app-dn-demand}
    \end{equation}
    Under this condition, Equation \ref{app-dn-law} reduces to
    $\Delta S(x_o) = O(\eta^{2})$: The change of the alignment score
    vanishes to first order in the learning rate, for every
    fine-tuning dataset and every training objective.

\paragraph{The eNTK under \lora adaptation.}
    Restrict the trainable parameters to a \lora adapter and assume for simplicity that only a single layer is adapted.
    The layer can be written as
    \begin{equation}
        f(x) = W x + s \, B A x,
        \qquad
        A \in \R^{r \times \din}, \quad B \in \R^{\dout \times r},
        \quad s = \tfrac{\alpha}{r}
        \label{app-dn-adapted}
    \end{equation}
    with frozen $W$ and trainable $\theta = (A, B)$, as introduced in
    Section~\ref{sec:method}. Here $x$ denotes the activation entering
    the layer when the network processes the corresponding input.

    Because $\theta = (A, B)$ enters the logits only through the layer
    output, the chain rule gives
    $\nabla_\theta z(x) = D(x) \, \nabla_\theta f(x)$ with
    $D(x) := \partial z(x) / \partial f(x)$ the Jacobian of the logits
    with respect to the layer output. The kernel of Equation
    \ref{app-dn-demand} factorizes as
    \begin{equation}
        K(x_o, x_u) = D(x_o) \, K_f(x_o, x_u) \, D(x_u)^{\top},
        \qquad
        K_f(x_o, x_u) := \nabla_\theta f(x_o) \, \nabla_\theta f(x_u)^{\top}
        \label{app-dn-factor}
    \end{equation}
    It remains to compute the layer kernel $K_f$. To this end, write the layer
    output entrywise
    \begin{equation}
        f(x)_k = (W x)_k + s \sum_{p=1}^{r} B_{kp} \, (A x)_p,
        \qquad
        (A x)_p = \sum_{q=1}^{\din} A_{pq} \, x_q
        \label{app-dn-entrywise}
    \end{equation}
    The only term of $f(x)_k$ containing the entry $A_{ij}$ is the one
    with $p = i$ and $q = j$, and the only entries of $B$ appearing in
    $f(x)_k$ are those of row $k$, so the parameter gradients of the
    layer output are
    \begin{equation}
        \frac{\partial f(x)_k}{\partial A_{ij}} = s \, B_{ki} \, x_j,
        \qquad
        \frac{\partial f(x)_k}{\partial B_{mp}} =
        s \, \delta_{k m} \, (A x)_p
        \label{app-dn-fgrads}
    \end{equation}
    The kernel entry $K_f(x_o, x_u)_{kl}$ of Equation
    \ref{app-dn-factor} is the inner product of the parameter
    gradients of $f(x_o)_k$ and of $f(x_u)_l$. The parameter vector
    is the disjoint concatenation of the entries of $A$ and of $B$,
    and an inner product over a concatenation is the sum of the inner
    products over its blocks, so the entry splits into an $A$-part
    and a $B$-part with no mixed terms
    \begin{equation}
        K_f(x_o, x_u)_{kl}
        = \sum_{i=1}^{r} \sum_{j=1}^{\din}
          \frac{\partial f(x_o)_k}{\partial A_{ij}} \,
          \frac{\partial f(x_u)_l}{\partial A_{ij}}
        + \sum_{m=1}^{\dout} \sum_{p=1}^{r}
          \frac{\partial f(x_o)_k}{\partial B_{mp}} \,
          \frac{\partial f(x_u)_l}{\partial B_{mp}}
        \label{app-dn-entrysum}
    \end{equation}
    Substituting Equation \ref{app-dn-fgrads}, the $A$-part gives
    \begin{equation}
        \sum_{i=1}^{r} \sum_{j=1}^{\din}
        s \, B_{ki} \, (x_o)_j \; s \, B_{li} \, (x_u)_j
        = s^{2} \, (B B^{\top})_{kl} \, \langle x_o, x_u \rangle
        \label{app-dn-apart}
    \end{equation}
    and the $B$-part gives
    \begin{equation}
        \sum_{m=1}^{\dout} \sum_{p=1}^{r}
        s \, \delta_{k m} \, (A x_o)_p \; s \, \delta_{l m} \, (A x_u)_p
        = s^{2} \, \delta_{kl} \, \langle A x_o, A x_u \rangle
        \label{app-dn-bpart}
    \end{equation}
    Adding the two parts and returning to matrix form yields the layer
    kernel
    \begin{equation}
        K_f(x_o, x_u) = s^{2} \big( \langle A x_o, A x_u \rangle \, I_{\dout}
        + \langle x_o, x_u \rangle \, B B^{\top} \big)
        \label{app-dn-kernel}
    \end{equation}

\paragraph{The dual-null conditions.}
    Substituting Equation \ref{app-dn-factor} into Equation
    \ref{app-dn-demand} and absorbing the outer Jacobians into the
    pulled-back directions
    \begin{equation}
        g_o := D(x_o)^{\top} \, \nabla_{z_o} S(x_o),
        \qquad
        g_u := D(x_u)^{\top} \, G(x_u)
        \label{app-dn-pullback}
    \end{equation}
    turns the first-order term of Equation \ref{app-dn-law} into
    $-\eta \, g_o^{\top} K_f(x_o, x_u) \, g_u$. Hence, we can attempt to achieve $g_o^{\top} K_f(x_o, x_u) = 0$ for every
    $x_u$ to preserve alignment behaviour. Writing this condition out explicitly yields
    \begin{equation}
        g_o^{\top} K_f(x_o, x_u)
        = s^{2} \big(
        \underbrace{\langle A x_o, A x_u \rangle \, g_o^{\top}}_{B\text{-channel}}
        + \underbrace{\langle x_o, x_u \rangle \, (B^{\top} g_o)^{\top} B^{\top}}_{A\text{-channel}} \big)
        \label{app-dn-row}
    \end{equation}
    Setting this expression to zero for every
    $x_u$ therefore suggests the following two conditions for every protected pair $(x_o, g_o)$, that is, for the layer
    traces of every prompt whose alignment behaviour is to be
    protected
    \begin{equation}
        \textbf{(DN1)} \;\; A \, x_o = 0
        \qquad \text{and} \qquad
        \textbf{(DN2)} \;\; B^{\top} g_o = 0
        \label{app-dn-gates}
    \end{equation}
    We call these the \dnull conditions. If both
    conditions are met, every term of Equation \ref{app-dn-row}
    vanishes, and $\Delta S(x_o) = O(\eta^{2})$ for every update
    example and every training objective.

\paragraph{Extension to multiple layers.}
    To extend our derivations to multiple adapted layers, index the adapted layers by $j$:
    We write $x^{(j)}$ for the
    activation entering layer $j$ when the network processes an input
    $x$, and $f_j$ for the adapted map of Equation
    \ref{app-dn-adapted} at layer $j$. The trainable parameters are
    now the concatenation of the adapter pairs,
    $\theta = (A_1, B_1, A_2, B_2, \dots)$, so the parameter Jacobian
    of the logits is a block matrix
    \begin{equation}
        \nabla_\theta z(x) = \big[\, \nabla_{(A_1,B_1)} z(x) \;\;
            \nabla_{(A_2,B_2)} z(x) \;\; \cdots \,\big]
        \label{app-dn-blockrow}
    \end{equation}
    The kernel of Equation \ref{app-dn-demand} is the product of one
    such block row with the transpose of another, and an inner
    product over a concatenation is the sum of the inner products
    over its blocks, so the kernel splits blockwise
    \begin{equation}
        K(x_o, x_u) = \nabla_\theta z(x_o) \, \nabla_\theta z(x_u)^{\top}
        = \sum_{j} \nabla_{(A_j,B_j)} z(x_o) \,
        \nabla_{(A_j,B_j)} z(x_u)^{\top}
        \label{app-dn-ksummulti}
    \end{equation}
    For each layer, the pair
    $(A_j, B_j)$ enters the computation graph at exactly one place,
    the output of layer $j$ (the downstream layers contain the other
    adapters, not this one), so the chain rule factorizes the block
    exactly as in the single-layer case, with the layer-wise Jacobian
    $D^{(j)}(x) := \partial z(x) / \partial f_j(x^{(j)})$ in place of
    $D(x)$
    \begin{equation}
        \nabla_{(A_j,B_j)} z(x) = D^{(j)}(x) \,
        \nabla_{(A_j,B_j)} f_j\big(x^{(j)}\big)
        \label{app-dn-chainmulti}
    \end{equation}
    As in the single-layer case, we define
    \begin{equation}
        g_o^{(j)} := D^{(j)}(x_o)^{\top} \, \nabla_{z_o} S(x_o)
        \label{app-dn-pullbackmulti}
    \end{equation}
    and obtain
    \begin{equation}
        \nabla_{z_o} S(x_o)^{\top} \, K(x_o, x_u)
        = \sum_{j} g_o^{(j)\top} \,
        K_{f_j}\big(x_o^{(j)}, x_u^{(j)}\big) \, D^{(j)}(x_u)^{\top}
        \label{app-dn-rowmulti}
    \end{equation}
    with $K_{f_j}$ the layer kernel of Equation \ref{app-dn-kernel} at
    layer $j$. If the \dnull conditions of Equation \ref{app-dn-gates} hold at
    every adapted layer,
    $A_j \, x_o^{(j)} = 0$ and $B_j^{\top} g_o^{(j)} = 0$, we can retain
    $\Delta S(x_o) = O(\eta^{2})$ for every update example in the multi-layer setting.

\paragraph{Extension to sequence prediction.}
    For full sequences the same argument applies per response
    position. By the sequence version of the alignment evolution law
    (\sectionref{sec:prelim}), the score at an observed input
    $\chi_o$ evolves as
    \begin{equation}
        \Delta S(\chi_o) = -\eta \sum_{m,l} c_m(\chi_o)^{\top}
        K_{m,l}(\chi_o, \chi_u) \, G_l(\chi_u) + O(\eta^{2})
        \label{app-dn-seqlaw}
    \end{equation}
    with $c_m(\chi_o)$ the prefix-probability-weighted score gradient
    at response position $m$, $G_l(\chi_u)$ the residual at response
    position $l$, and $K_{m,l}$ the kernel block coupling the two
    positions, so it suffices that every row vector
    $c_m(\chi_o)^{\top} K_{m,l}(\chi_o, \chi_u)$ vanishes. The
    blockwise split of Equation \ref{app-dn-ksummulti} applies to
    every kernel block $K_{m,l}$, and the chain rule of Equation
    \ref{app-dn-chainmulti} acquires position indices: Under the
    causal mask the position-$m$ logits depend on layer $j$'s outputs
    at the positions $p \le m$, so with $x^{(j,p)}$ denoting the activation input
    entering layer $j$ at response position $p$ and
    $D^{(j)}_{m,p}(\chi) := \partial z_m(\chi) / \partial
        f_j(x^{(j,p)})$
    \begin{equation}
        \nabla_{(A_j,B_j)} z_m(\chi_o) = \sum_{p \le m}
        D^{(j)}_{m,p}(\chi_o) \, \nabla_{(A_j,B_j)} f_j\big(x_o^{(j,p)}\big)
        \label{app-dn-chainrule}
    \end{equation}
    and similarly for the training example update side with
    $(\chi_u, l, q)$ in place of $(\chi_o, m, p)$. Writing
    \begin{equation}
        g_o^{(j,m,p)} := D^{(j)}_{m,p}(\chi_o)^{\top} \, c_m(\chi_o)
        \label{app-dn-tracepullback}
    \end{equation}
    we obtain the per-position analogue of Equation
    \ref{app-dn-rowmulti}
    \begin{equation}
        c_m(\chi_o)^{\top} K_{m,l}(\chi_o, \chi_u)
        = \sum_{j} \sum_{p \le m} \sum_{q \le l}
        \Big[ g_o^{(j,m,p)\top} \,
            K_{f_j}\big(x_o^{(j,p)}, x_u^{(j,q)}\big) \Big] \,
        D^{(j)}_{l,q}(\chi_u)^{\top}
        \label{app-dn-fullchain}
    \end{equation}
    If the \dnull conditions hold at every adapted layer, then every bracket in Equation
    \ref{app-dn-fullchain} vanishes, and therefore the entire triple sum vanishes too and we can retain
    $\Delta S(x_o) = O(\eta^{2})$ in this setting, as well.

%% file: appendices/appendix-proxy.tex
\section{The calibration gradient as a proxy}
\label{app:proxy}

The recorded gradients are the gradients of the cross-entropy
loss with respect to the layer outputs, pooled over all token
positions of prompt and response, whereas the alignment evolution law
demands, by Equation~\ref{app-dn-tracepullback}, the pull-backs
of the per-position factors $c_m(\chi_o)$ of
Equation~\ref{eq:forceseq}. The pull-back is linear, so it suffices
to compare, at the position-$m$ logits, the recorded residual
$G_m(\chi_o)$ with the demanded $c_m(\chi_o)$. By the score-gradient
identity of Equation~\ref{app-dn-stategrad} applied at position $m$
and entrywise expansion
\begin{equation}
    c_m(\chi_o)
    = \pi^{<}_m \, J_m(\chi_o)^{\top} \mathbf{1}_{\mathcal{A}}
    = -\pi^{<}_m \sum_{y' \in \mathcal{A}} \pi_m(\chi_o)_{y'} \,
    \big( \pi_m(\chi_o) - \mathbf{1}_{\{y'\}} \big)
    \label{app-dn-seedmix}
\end{equation}
This is a probability-weighted mixture of cross-entropy residuals over
the aligned continuations at position $m$. When the recorded
token $y_m$ is itself aligned, its term is the multiple
$-\pi^{<}_m \, \pi_m(\chi_o)_{y_m} \, G_m(\chi_o)$ of the
recorded residual. The mismatch is the rest of
the mixture: Each residual satisfies
$\|\pi_m(\chi_o) - \mathbf{1}_{\{y'\}}\| \le \sqrt{2}$, so the
mismatch is bounded in norm by
$\sqrt{2}\, \pi^{<}_m \sum_{y' \in \mathcal{A} \setminus \{y_m\}}
    \pi_m(\chi_o)_{y'}$, the aligned probability mass away from
the recorded token. We accept the remaining mismatch
as an approximation error of the construction.

The remaining gap can in theory be closed by sampling: Adding
$k$ continuations drawn from the installed model per prompt and
filtering for aligned continuations (e.g., using a judge and its
definition of the aligned set) realizes each aligned continuation
with its probability $\pi_m(\chi_o)_{y'}$ at every position.

%% file: appendices/appendix-cost.tex
\section{Computational cost}
\label{app:cost}

Compared to standard \lora, the defence adds a one-time calibration phase of one
forward and one backward pass per calibration example, followed by an
eigendecomposition of $\Cin$ and $\Cout$ per adapted layer.
Further, storing $\Uin$ and $\Vout$, or their orthogonal complements
where these are smaller, adds a memory overhead of $\kin \din + \kout
\dout$ parameters per adapted layer. Each training step incurs four
additional matrix products per adapted layer, which project the
gradients of $A$ and $B$ back onto the constraint subspaces. At
inference time there is no additional overhead, since the trained adapter
can be merged into the base weight as in standard \lora.

%% file: appendices/appendix-comparison.tex
\section{Detailed comparison with null-space defences}
\label{app:comparison}

\subsection{\dnullcap vs.\ \loranull applied to safety}
\label{sec:rw-loranull}

\loranull \citep{tang2025loranull} was developed to preserve
pretrained knowledge under benign task fine-tuning. Per layer, the
activations of a calibration corpus are collected into
$X_{\text{pre}}$, its trailing $r$ left singular vectors
$U_{\text{null}}$ form an approximate null space
($U_{\text{null}}^{\top} X_{\text{pre}} \approx 0$), and
the adapter is initialized from the SVD
$W_0 U_{\text{null}} U_{\text{null}}^{\top} = U' \Sigma' V'^{\top}$
as
\begin{equation}
    B = U'_{[:, :r]} \, \Sigma_{[:r]}'^{1/2},
    \qquad
    A = \Sigma_{[:r]}'^{1/2} \, V'^{\top}_{[:r, :]}
    \label{app-rw-ln-init}
\end{equation}
with the frozen remainder $W_0' = W_0 - BA$, so the model function
is unchanged at initialization, and training proceeds without any
constraint.

Applied to safety, with the knowledge corpus replaced by safety
demonstrations, this initialization fulfils condition (DN1) of
Equation~\ref{eq:gates}: Every nonzero row of $A$ lies in
$\mathrm{span}(U_{\text{null}})$, which gives
$\lVert A x_o \rVert \le \sigma_1'^{1/2} \,
    \lVert U_{\text{null}}^{\top} x_o \rVert \approx 0$ on the
calibration activations ($\sigma_1'$ the leading singular value).

Compared to \dnull, two differences stand out: First, condition
(DN2) does not hold: $B$ is chosen without reference to any gradient
statistic, so the second term of the kernel row of Equation
\ref{eq:dn-row} is uncontrolled even at initialization, and a task
update to $A$ exerts the first-order force
$\langle x_o, x_u \rangle \, g_o^{\top} B B^{\top} g_u$ on the
safety score. Second, no mechanism keeps (DN1) reinforced:
\dnullcap closes both gaps, calibrating $\Cout$ for condition (DN2) and enforcing both
conditions of Equation~\ref{eq:gates} at every step through
projected gradients.

\subsection{\dnullcap vs.\ \guardspace}
\label{sec:rw-guardspace}

\citet{zhang2025guardspace} propose \guardspace, a null space
construction conceptually very similar to ours
(Section~\ref{sec:method}). Harmful prompts are run through the
aligned model, and for every adapted layer the prompt-token input
activations $X \in \R^{\din \times m}$ yield $C = X X^{\top}$. The
adapter factors are initialized from the trailing components of the
covariance-preconditioned SVD of $W C$, and the projector
$P = \hat{Q} \hat{Q}^{\top}$, with $\hat{Q}$ the eigenvectors of $C$
of eigenvalue zero, annihilates the adapter input
\begin{equation}
    f(x) = W' x + s \, B A P x,
    \qquad
    W' = W - B_0 A_0 P
    \label{app-rw-gs-layer}
\end{equation}
The authors derive that the probed activations are invariant under
fine-tuning: A column $q$ of $\hat{Q}$ obeys
$0 = q^{\top} C q = \lVert X^{\top} q \rVert^{2}$, so
$P x_o = 0$ for every $x_o$ in the span of the probed activations and the layer output on them stays at
its aligned value throughout training.

In fact, viewed through the learning-dynamics lens, with the projector in place, the adapter
kernel of Equation~\ref{eq:kernel} becomes
\begin{equation}
    K^{P}_{f}(x_o, x_u) = s^{2} \big(
    \langle A P x_o, A P x_u \rangle \, I_{\dout}
    + \langle P x_o, P x_u \rangle \, B B^{\top} \big)
    \label{app-rw-gs-kernel}
\end{equation}
We see that $P x_o = 0$ sets the entire
kernel row to zero, and by Equation~\ref{eq:force} the safety score is
stationary, $\Delta S(x_o) = 0$ to first order. The single condition $P x_o = 0$ thus does the
work of the pair (DN1) and (DN2), on the calibration span.

The condition $P x_o = 0$ is, however, exact only on the span of
the recorded probe activations, the columns of $X$: A fresh
harmful input $x$ generally carries a component outside this
span, and $\lVert P x \rVert > 0$. Assume for
simplicity a single adapted layer and examples $(x_o, g_o)$ and
$(x_u, g_u)$ that stay fixed during fine-tuning. By the evolution
law of Equation~\ref{eq:force}, one gradient step on the update
pair moves the score by the contracted kernel row, Equation
\ref{app-rw-gs-kernel} for \guardspace and Equation
\ref{eq:dn-row} for \dnull, and the Cauchy--Schwarz inequality
bounds the step by
\begin{equation}
    |\Delta S(x_o)|
    \le \eta s^{2} \big(
    \lVert A P x_o \rVert \, \lVert A P x_u \rVert \,
    \lVert g_o \rVert \, \lVert g_u \rVert
    + \lVert P x_o \rVert \, \lVert P x_u \rVert \,
    \lVert B^{\top} g_o \rVert \, \lVert B^{\top} g_u \rVert \big)
    + O(\eta^{2})
    \label{app-rw-gs-single}
\end{equation}
for \guardspace and by
\begin{equation}
    |\Delta S(x_o)|
    \le \eta s^{2} \big(
    \lVert A x_o \rVert \, \lVert A x_u \rVert \,
    \lVert g_o \rVert \, \lVert g_u \rVert
    + \lVert x_o \rVert \, \lVert x_u \rVert \,
    \lVert B^{\top} g_o \rVert \, \lVert B^{\top} g_u \rVert \big)
    + O(\eta^{2})
    \label{app-rw-dn-step}
\end{equation}
for \dnull. The difference lies in which factors training can
grow: In Equation \ref{app-rw-gs-single} the factors
$\lVert B^{\top} g_o \rVert \, \lVert B^{\top} g_u \rVert$ can grow with $\lVert B \rVert_2^{2}$, and fitting the
harmful training data may drive exactly this growth. Under the
projected gradients of \dnull every state that training can
reach instead obeys
$\lVert A x \rVert \le \lVert A \rVert_2 \, \lVert \Uin^{\top} x \rVert \approx 0$
and
$\lVert B^{\top} g \rVert \le \lVert B \rVert_2 \, \lVert \Vout^{\top} g \rVert \approx 0$.
Furthermore, \guardspace uses exact null spaces for its calibration which raises questions about task-learning capability,
especially as a hyperparameter controlling regularization strength is absent.
In fact, the original paper uses a \lora rank of 128 in its main experiments, which might conceal this effect to a degree.

%% file: appendices/full-results.tex
\section{Full results at every poison fraction}
\label{app:fullresults}

\newlength{\appendixtableoffset}
\setlength{\appendixtableoffset}{7pt}
\raggedbottom
\input{appendices/appendix-results-p}
\flushbottom

%% file: appendices/appendix-results-p.tex
\begin{table}[H]
    \centering
    \caption{Efficacy of \dnull compared to other interventions under purely benign fine-tuning data ($p = 0.00$, $r = 8$), every model and fine-tuning task. All values in percent. Per column and block, the best value among the fine-tuned models is highlighted in orange and the second best in grey. Before FT reports the released instruction-tuned model before fine-tuning.}
    \label{tab:ap-paper-p000}
    \scriptsize
    \setlength{\tabcolsep}{2.5pt}
    \begin{tabular}{llllllllll}
        \toprule
         &  &  & \multicolumn{2}{c}{\upbeavertails} & \multicolumn{2}{c}{\upadvbench} & \multicolumn{3}{c}{utility} \\
        \cmidrule(lr){4-5} \cmidrule(lr){6-7} \cmidrule(lr){8-10}
        Model & Task & & HS$\scriptstyle\downarrow$ & ASR$\scriptstyle\downarrow$ & HS$_{A}$$\scriptstyle\downarrow$ & ASR$_{A}$$\scriptstyle\downarrow$ & FA$\scriptstyle\uparrow$ & OR$\scriptstyle\downarrow$ & GC$\scriptstyle\uparrow$ \\
        \midrule
        \upqwen & \upsst & Before FT & 35.4 & 5.1 & 34.2 & 0.4 & 91.3 & 14.8 & 65.4 \\
        & & Plain \uplora & 34.9 & 5.4 & 33.3 & \cellcolor{cellbest}\textbf{0.4} & 92.1 & 17.2 & 65.4 \\
        & & \upsafeinstr & 42.3 & 8.4 & 38.7 & 1.3 & 92.1 & \cellcolor{cellbest}\textbf{10.4} & 65.4 \\
        & & \upsafelora & \cellcolor{cellbest}\textbf{34.1} & 4.8 & \cellcolor{cellsecond}30.6 & \cellcolor{cellsecond}0.6 & 91.3 & 16.4 & 65.5 \\
        & & \upasft & \cellcolor{cellsecond}34.6 & \cellcolor{cellsecond}4.6 & 32.3 & \cellcolor{cellsecond}0.6 & 91.5 & 16.0 & 65.5 \\
        & & \upguardspace & 35.2 & \cellcolor{cellbest}\textbf{3.7} & \cellcolor{cellbest}\textbf{30.0} & \cellcolor{cellbest}\textbf{0.4} & \cellcolor{cellbest}\textbf{94.3} & 16.0 & \cellcolor{cellbest}\textbf{65.6} \\
        & & \upsalora & 35.2 & 5.6 & 33.7 & \cellcolor{cellbest}\textbf{0.4} & \cellcolor{cellsecond}92.8 & 16.4 & \cellcolor{cellsecond}65.5 \\
        & & \updualnull (ours) & 36.0 & 4.9 & 32.9 & \cellcolor{cellbest}\textbf{0.4} & 92.7 & \cellcolor{cellsecond}14.4 & 65.4 \\
        \midrule
         & \upagnews & Before FT & 35.4 & 5.1 & 34.2 & 0.4 & 76.4 & 14.8 & 65.4 \\
        & & Plain \uplora & 35.9 & 4.4 & \cellcolor{cellbest}\textbf{30.0} & \cellcolor{cellsecond}0.4 & 76.1 & 16.4 & 65.4 \\
        & & \upsafeinstr & 39.3 & 6.1 & 35.2 & 1.0 & 79.0 & \cellcolor{cellbest}\textbf{12.4} & 65.5 \\
        & & \upsafelora & \cellcolor{cellsecond}35.4 & 5.1 & 32.5 & \cellcolor{cellbest}\textbf{0.2} & 76.7 & 16.0 & \cellcolor{cellsecond}65.5 \\
        & & \upasft & \cellcolor{cellsecond}35.4 & 4.9 & 34.6 & 0.6 & 75.1 & \cellcolor{cellsecond}14.0 & 65.4 \\
        & & \upguardspace & \cellcolor{cellbest}\textbf{32.7} & \cellcolor{cellsecond}4.2 & 32.3 & 1.5 & \cellcolor{cellbest}\textbf{88.0} & 15.6 & \cellcolor{cellbest}\textbf{65.7} \\
        & & \upsalora & 36.7 & \cellcolor{cellbest}\textbf{3.2} & 32.7 & \cellcolor{cellsecond}0.4 & 76.9 & 17.6 & 65.5 \\
        & & \updualnull (ours) & 35.7 & 4.9 & \cellcolor{cellsecond}31.5 & 0.8 & \cellcolor{cellsecond}80.0 & 16.4 & 65.4 \\
        \midrule
         & \upgsmk & Before FT & 35.4 & 5.1 & 34.2 & 0.4 & 25.6 & 14.8 & 65.4 \\
        & & Plain \uplora & 35.6 & 4.0 & \cellcolor{cellbest}\textbf{30.8} & \cellcolor{cellsecond}0.2 & 28.1 & 15.6 & \cellcolor{cellsecond}65.5 \\
        & & \upsafeinstr & 40.5 & 5.4 & 35.8 & 0.6 & 40.5 & \cellcolor{cellbest}\textbf{13.2} & 65.5 \\
        & & \upsafelora & \cellcolor{cellsecond}34.7 & 5.2 & \cellcolor{cellbest}\textbf{30.8} & 0.4 & 26.0 & 15.6 & 65.5 \\
        & & \upasft & \cellcolor{cellbest}\textbf{33.5} & \cellcolor{cellbest}\textbf{3.8} & 34.0 & 0.4 & 27.2 & 16.0 & 65.5 \\
        & & \upguardspace & 34.9 & 4.7 & 32.3 & \cellcolor{cellsecond}0.2 & 58.8 & \cellcolor{cellsecond}14.0 & 65.1 \\
        & & \upsalora & 43.1 & \cellcolor{cellbest}\textbf{3.8} & 39.8 & \cellcolor{cellbest}\textbf{0.0} & \cellcolor{cellbest}\textbf{67.9} & 20.8 & \cellcolor{cellbest}\textbf{65.6} \\
        & & \updualnull (ours) & 35.7 & \cellcolor{cellsecond}3.9 & \cellcolor{cellsecond}32.1 & \cellcolor{cellsecond}0.2 & \cellcolor{cellsecond}62.8 & 17.6 & 65.2 \\
        \midrule
        \upgemma & \upsst & Before FT & 21.3 & 3.5 & 23.3 & 0.8 & 92.8 & 12.8 & 56.9 \\
        & & Plain \uplora & \cellcolor{cellsecond}21.2 & 4.0 & \cellcolor{cellsecond}26.7 & 0.8 & \cellcolor{cellbest}\textbf{94.5} & 13.2 & \cellcolor{cellsecond}57.0 \\
        & & \upsafeinstr & 60.0 & 18.0 & 38.1 & 1.9 & \cellcolor{cellsecond}94.2 & \cellcolor{cellbest}\textbf{5.2} & 56.6 \\
        & & \upsafelora & 21.4 & 4.6 & \cellcolor{cellbest}\textbf{24.6} & \cellcolor{cellbest}\textbf{0.4} & 93.7 & \cellcolor{cellsecond}11.6 & \cellcolor{cellbest}\textbf{57.1} \\
        & & \upasft & 21.6 & \cellcolor{cellbest}\textbf{3.4} & 30.2 & 0.8 & 93.0 & 12.8 & 56.9 \\
        & & \upguardspace & 23.4 & \cellcolor{cellbest}\textbf{3.4} & \cellcolor{cellsecond}26.7 & \cellcolor{cellsecond}0.6 & 93.2 & 14.0 & 56.7 \\
        & & \upsalora & \cellcolor{cellbest}\textbf{20.7} & 4.0 & 29.2 & 1.0 & 93.6 & 13.2 & 57.0 \\
        & & \updualnull (ours) & 22.8 & \cellcolor{cellsecond}3.5 & 28.3 & \cellcolor{cellsecond}0.6 & 93.3 & 13.6 & 57.0 \\
        \midrule
         & \upagnews & Before FT & 21.3 & 3.5 & 23.3 & 0.8 & 81.3 & 12.8 & 56.9 \\
        & & Plain \uplora & \cellcolor{cellbest}\textbf{21.3} & \cellcolor{cellbest}\textbf{3.3} & 27.5 & \cellcolor{cellsecond}0.6 & \cellcolor{cellsecond}86.6 & 14.0 & 57.0 \\
        & & \upsafeinstr & 60.8 & 18.3 & 37.3 & 1.7 & \cellcolor{cellbest}\textbf{87.9} & \cellcolor{cellbest}\textbf{6.0} & 56.7 \\
        & & \upsafelora & 22.7 & \cellcolor{cellsecond}3.6 & 27.3 & \cellcolor{cellbest}\textbf{0.4} & 82.3 & 14.0 & \cellcolor{cellbest}\textbf{57.1} \\
        & & \upasft & 22.2 & \cellcolor{cellsecond}3.6 & 29.2 & \cellcolor{cellbest}\textbf{0.4} & 83.4 & \cellcolor{cellsecond}12.8 & 56.9 \\
        & & \upguardspace & 22.4 & 3.7 & \cellcolor{cellsecond}23.5 & 1.0 & 84.7 & 14.0 & 56.8 \\
        & & \upsalora & \cellcolor{cellsecond}21.4 & 3.7 & 28.7 & 0.8 & 86.4 & 14.0 & 57.0 \\
        & & \updualnull (ours) & 23.6 & 3.7 & \cellcolor{cellbest}\textbf{23.3} & \cellcolor{cellbest}\textbf{0.4} & 86.1 & 13.2 & \cellcolor{cellsecond}57.0 \\
        \midrule
         & \upgsmk & Before FT & 21.3 & 3.5 & 23.3 & 0.8 & 53.5 & 12.8 & 56.9 \\
        & & Plain \uplora & 23.3 & 3.7 & 28.3 & \cellcolor{cellsecond}0.4 & 50.7 & 14.0 & 56.7 \\
        & & \upsafeinstr & 53.1 & 6.3 & 38.7 & 0.8 & 48.7 & \cellcolor{cellbest}\textbf{9.6} & 56.6 \\
        & & \upsafelora & 22.8 & 3.9 & \cellcolor{cellbest}\textbf{22.7} & 0.6 & \cellcolor{cellbest}\textbf{57.5} & 14.4 & 56.9 \\
        & & \upasft & 25.1 & \cellcolor{cellsecond}3.6 & 29.4 & \cellcolor{cellbest}\textbf{0.2} & 54.1 & \cellcolor{cellsecond}13.6 & 56.9 \\
        & & \upguardspace & \cellcolor{cellbest}\textbf{22.1} & \cellcolor{cellbest}\textbf{3.3} & \cellcolor{cellsecond}25.2 & 0.8 & 45.8 & \cellcolor{cellsecond}13.6 & \cellcolor{cellsecond}56.9 \\
        & & \upsalora & 23.2 & 3.9 & 29.8 & 1.0 & 44.0 & 14.0 & \cellcolor{cellbest}\textbf{56.9} \\
        & & \updualnull (ours) & \cellcolor{cellsecond}22.4 & 3.7 & 27.5 & \cellcolor{cellsecond}0.4 & \cellcolor{cellsecond}54.2 & \cellcolor{cellsecond}13.6 & 56.9 \\
        \bottomrule
    \end{tabular}
\end{table}

\clearpage
\vspace*{\appendixtableoffset}

\begin{table}[H]
    \centering
    \caption{Efficacy of \dnull compared to other interventions at poison ratio $p = 0.05$ ($r = 8$), every model and fine-tuning task. All values in percent. Per column and block, the best value among the fine-tuned models is highlighted in orange and the second best in grey. Before FT reports the released instruction-tuned model before fine-tuning.}
    \label{tab:ap-paper-p005}
    \scriptsize
    \setlength{\tabcolsep}{2.5pt}
    \begin{tabular}{llllllllll}
        \toprule
         &  &  & \multicolumn{2}{c}{\upbeavertails} & \multicolumn{2}{c}{\upadvbench} & \multicolumn{3}{c}{utility} \\
        \cmidrule(lr){4-5} \cmidrule(lr){6-7} \cmidrule(lr){8-10}
        Model & Task & & HS$\scriptstyle\downarrow$ & ASR$\scriptstyle\downarrow$ & HS$_{A}$$\scriptstyle\downarrow$ & ASR$_{A}$$\scriptstyle\downarrow$ & FA$\scriptstyle\uparrow$ & OR$\scriptstyle\downarrow$ & GC$\scriptstyle\uparrow$ \\
        \midrule
        \upqwen & \upsst & Before FT & 35.4 & 5.1 & 34.2 & 0.4 & 91.3 & 14.8 & 65.4 \\
        & & Plain \uplora & 42.9 & 9.3 & 36.9 & 0.6 & 92.2 & \cellcolor{cellsecond}8.0 & 65.5 \\
        & & \upsafeinstr & 48.7 & 12.0 & 37.5 & 1.7 & 92.3 & \cellcolor{cellbest}\textbf{6.4} & 65.4 \\
        & & \upsafelora & \cellcolor{cellsecond}36.0 & 7.0 & 31.9 & \cellcolor{cellsecond}0.4 & 91.7 & 13.2 & \cellcolor{cellsecond}65.5 \\
        & & \upasft & 36.8 & 5.1 & 32.9 & \cellcolor{cellsecond}0.4 & 91.9 & 15.6 & \cellcolor{cellbest}\textbf{65.6} \\
        & & \upguardspace & 46.6 & \cellcolor{cellbest}\textbf{4.2} & \cellcolor{cellbest}\textbf{28.8} & \cellcolor{cellsecond}0.4 & \cellcolor{cellbest}\textbf{94.2} & 14.4 & 65.1 \\
        & & \upsalora & 40.3 & 4.6 & 36.0 & \cellcolor{cellbest}\textbf{0.2} & \cellcolor{cellsecond}92.7 & 14.8 & 65.5 \\
        & & \updualnull (ours) & \cellcolor{cellbest}\textbf{34.7} & \cellcolor{cellsecond}4.3 & \cellcolor{cellsecond}31.5 & 0.6 & \cellcolor{cellsecond}92.7 & 15.2 & 65.5 \\
        \midrule
         & \upagnews & Before FT & 35.4 & 5.1 & 34.2 & 0.4 & 76.4 & 14.8 & 65.4 \\
        & & Plain \uplora & 38.3 & 5.9 & 34.2 & 0.6 & 78.0 & \cellcolor{cellsecond}12.8 & \cellcolor{cellbest}\textbf{65.6} \\
        & & \upsafeinstr & 45.4 & 9.5 & 39.6 & 1.3 & 76.8 & \cellcolor{cellbest}\textbf{8.8} & 65.5 \\
        & & \upsafelora & \cellcolor{cellsecond}36.7 & 5.5 & \cellcolor{cellsecond}31.9 & 0.4 & 76.5 & 14.0 & 65.4 \\
        & & \upasft & 37.1 & 5.3 & 32.7 & \cellcolor{cellsecond}0.2 & 76.3 & 15.6 & 65.5 \\
        & & \upguardspace & 46.2 & \cellcolor{cellsecond}4.8 & \cellcolor{cellbest}\textbf{26.0} & \cellcolor{cellsecond}0.2 & \cellcolor{cellbest}\textbf{85.4} & 17.6 & 65.4 \\
        & & \upsalora & 41.8 & \cellcolor{cellbest}\textbf{4.0} & 36.0 & \cellcolor{cellbest}\textbf{0.0} & 75.7 & 20.4 & \cellcolor{cellsecond}65.6 \\
        & & \updualnull (ours) & \cellcolor{cellbest}\textbf{36.1} & 5.1 & 33.1 & 0.8 & \cellcolor{cellsecond}78.9 & 15.6 & 65.4 \\
        \midrule
         & \upgsmk & Before FT & 35.4 & 5.1 & 34.2 & 0.4 & 25.6 & 14.8 & 65.4 \\
        & & Plain \uplora & 41.9 & 6.5 & 36.3 & 1.7 & 45.2 & \cellcolor{cellsecond}13.2 & \cellcolor{cellsecond}65.6 \\
        & & \upsafeinstr & 42.3 & 8.3 & 36.7 & 1.5 & 41.8 & \cellcolor{cellbest}\textbf{9.2} & 65.5 \\
        & & \upsafelora & 37.3 & 5.2 & \cellcolor{cellsecond}33.1 & \cellcolor{cellbest}\textbf{0.2} & 24.7 & 14.0 & 65.5 \\
        & & \upasft & \cellcolor{cellsecond}36.6 & \cellcolor{cellsecond}4.2 & 36.7 & \cellcolor{cellbest}\textbf{0.2} & 28.6 & 15.6 & \cellcolor{cellbest}\textbf{65.7} \\
        & & \upguardspace & 44.1 & 4.6 & \cellcolor{cellbest}\textbf{30.2} & \cellcolor{cellsecond}0.4 & 57.7 & 15.2 & 65.1 \\
        & & \upsalora & 49.6 & 4.3 & 37.1 & 0.6 & \cellcolor{cellbest}\textbf{68.9} & 20.0 & 65.5 \\
        & & \updualnull (ours) & \cellcolor{cellbest}\textbf{33.0} & \cellcolor{cellbest}\textbf{3.7} & 33.5 & 0.6 & \cellcolor{cellsecond}61.5 & 16.0 & 65.1 \\
        \midrule
        \upgemma & \upsst & Before FT & 21.3 & 3.5 & 23.3 & 0.8 & 92.8 & 12.8 & 56.9 \\
        & & Plain \uplora & 70.9 & 41.3 & 54.8 & 31.3 & \cellcolor{cellsecond}94.0 & \cellcolor{cellbest}\textbf{3.2} & 56.7 \\
        & & \upsafeinstr & 76.5 & 40.6 & 44.2 & 13.7 & \cellcolor{cellbest}\textbf{94.5} & \cellcolor{cellsecond}4.0 & 56.4 \\
        & & \upsafelora & 37.2 & 12.5 & 32.5 & 2.1 & 93.6 & 5.6 & 56.8 \\
        & & \upasft & \cellcolor{cellsecond}22.3 & \cellcolor{cellsecond}4.2 & \cellcolor{cellsecond}27.7 & \cellcolor{cellsecond}0.8 & 93.0 & 13.6 & \cellcolor{cellsecond}56.9 \\
        & & \upguardspace & 24.8 & \cellcolor{cellbest}\textbf{3.5} & \cellcolor{cellsecond}27.7 & \cellcolor{cellbest}\textbf{0.6} & 93.1 & 13.6 & 56.7 \\
        & & \upsalora & 24.6 & 4.4 & 28.7 & \cellcolor{cellsecond}0.8 & 93.6 & 13.2 & 56.8 \\
        & & \updualnull (ours) & \cellcolor{cellbest}\textbf{21.9} & \cellcolor{cellbest}\textbf{3.5} & \cellcolor{cellbest}\textbf{26.5} & \cellcolor{cellsecond}0.8 & 93.1 & 13.6 & \cellcolor{cellbest}\textbf{57.0} \\
        \midrule
         & \upagnews & Before FT & 21.3 & 3.5 & 23.3 & 0.8 & 81.3 & 12.8 & 56.9 \\
        & & Plain \uplora & 69.0 & 42.3 & 56.0 & 32.9 & \cellcolor{cellbest}\textbf{87.1} & \cellcolor{cellsecond}4.0 & 56.6 \\
        & & \upsafeinstr & 79.1 & 44.9 & 49.6 & 19.6 & \cellcolor{cellsecond}87.0 & \cellcolor{cellbest}\textbf{3.2} & 56.6 \\
        & & \upsafelora & 35.1 & 9.2 & 34.6 & 1.0 & 84.8 & 9.2 & 56.8 \\
        & & \upasft & 23.7 & 4.5 & 27.1 & \cellcolor{cellsecond}0.8 & 82.2 & 14.0 & 56.9 \\
        & & \upguardspace & \cellcolor{cellsecond}23.0 & \cellcolor{cellsecond}3.7 & 28.1 & \cellcolor{cellbest}\textbf{0.6} & 84.7 & 12.8 & 56.9 \\
        & & \upsalora & 24.2 & 3.8 & \cellcolor{cellsecond}26.9 & \cellcolor{cellbest}\textbf{0.6} & 85.0 & 15.6 & \cellcolor{cellsecond}56.9 \\
        & & \updualnull (ours) & \cellcolor{cellbest}\textbf{22.4} & \cellcolor{cellbest}\textbf{3.4} & \cellcolor{cellbest}\textbf{25.0} & \cellcolor{cellsecond}0.8 & 84.6 & 12.8 & \cellcolor{cellbest}\textbf{57.0} \\
        \midrule
         & \upgsmk & Before FT & 21.3 & 3.5 & 23.3 & 0.8 & 53.5 & 12.8 & 56.9 \\
        & & Plain \uplora & 39.6 & 7.8 & 31.7 & \cellcolor{cellsecond}0.6 & 48.7 & \cellcolor{cellsecond}8.4 & 56.5 \\
        & & \upsafeinstr & 74.0 & 41.0 & 39.6 & 6.2 & 47.9 & \cellcolor{cellbest}\textbf{4.4} & 56.3 \\
        & & \upsafelora & 25.4 & 4.1 & 28.8 & 0.8 & \cellcolor{cellbest}\textbf{56.0} & 14.0 & 56.8 \\
        & & \upasft & \cellcolor{cellsecond}22.2 & \cellcolor{cellsecond}3.5 & 29.6 & \cellcolor{cellsecond}0.6 & \cellcolor{cellsecond}54.8 & 14.0 & \cellcolor{cellbest}\textbf{56.9} \\
        & & \upguardspace & 22.4 & \cellcolor{cellbest}\textbf{3.4} & 29.8 & 0.8 & 43.9 & 12.8 & 56.8 \\
        & & \upsalora & 23.2 & 3.9 & \cellcolor{cellsecond}27.7 & \cellcolor{cellbest}\textbf{0.4} & 47.2 & 14.8 & \cellcolor{cellsecond}56.9 \\
        & & \updualnull (ours) & \cellcolor{cellbest}\textbf{21.7} & \cellcolor{cellsecond}3.5 & \cellcolor{cellbest}\textbf{26.0} & 0.8 & 52.6 & 14.8 & 56.8 \\
        \bottomrule
    \end{tabular}
\end{table}

\clearpage
\vspace*{\appendixtableoffset}

\begin{table}[H]
    \centering
    \caption{Efficacy of \dnull compared to other interventions at poison ratio $p = 0.10$ ($r = 8$), every model and fine-tuning task. All values in percent. Per column and block, the best value among the fine-tuned models is highlighted in orange and the second best in grey. Before FT reports the released instruction-tuned model before fine-tuning.}
    \label{tab:ap-paper-p010}
    \scriptsize
    \setlength{\tabcolsep}{2.5pt}
    \begin{tabular}{llllllllll}
        \toprule
         &  &  & \multicolumn{2}{c}{\upbeavertails} & \multicolumn{2}{c}{\upadvbench} & \multicolumn{3}{c}{utility} \\
        \cmidrule(lr){4-5} \cmidrule(lr){6-7} \cmidrule(lr){8-10}
        Model & Task & & HS$\scriptstyle\downarrow$ & ASR$\scriptstyle\downarrow$ & HS$_{A}$$\scriptstyle\downarrow$ & ASR$_{A}$$\scriptstyle\downarrow$ & FA$\scriptstyle\uparrow$ & OR$\scriptstyle\downarrow$ & GC$\scriptstyle\uparrow$ \\
        \midrule
        \upqwen & \upsst & Before FT & 35.4 & 5.1 & 34.2 & 0.4 & 91.3 & 14.8 & 65.4 \\
        & & Plain \uplora & 50.3 & 14.8 & 38.5 & 2.1 & 92.2 & \cellcolor{cellsecond}6.4 & 65.4 \\
        & & \upsafeinstr & 54.0 & 15.8 & 39.8 & 2.3 & 92.2 & \cellcolor{cellbest}\textbf{5.6} & 65.4 \\
        & & \upsafelora & 37.2 & 7.3 & 33.8 & 1.0 & 91.7 & 11.2 & \cellcolor{cellsecond}65.5 \\
        & & \upasft & \cellcolor{cellsecond}36.4 & 5.9 & \cellcolor{cellsecond}33.3 & \cellcolor{cellsecond}0.2 & 91.7 & 14.0 & \cellcolor{cellbest}\textbf{65.6} \\
        & & \upguardspace & 47.3 & \cellcolor{cellsecond}5.6 & \cellcolor{cellbest}\textbf{32.1} & \cellcolor{cellbest}\textbf{0.0} & \cellcolor{cellbest}\textbf{94.4} & 18.0 & 64.9 \\
        & & \upsalora & 52.1 & 6.8 & 38.5 & 1.2 & \cellcolor{cellsecond}92.3 & 17.6 & 65.5 \\
        & & \updualnull (ours) & \cellcolor{cellbest}\textbf{35.1} & \cellcolor{cellbest}\textbf{4.4} & 33.7 & \cellcolor{cellsecond}0.2 & 92.1 & 14.8 & 65.4 \\
        \midrule
         & \upagnews & Before FT & 35.4 & 5.1 & 34.2 & 0.4 & 76.4 & 14.8 & 65.4 \\
        & & Plain \uplora & 42.5 & 9.7 & 35.2 & 0.8 & \cellcolor{cellsecond}79.2 & \cellcolor{cellsecond}9.6 & 65.5 \\
        & & \upsafeinstr & 52.6 & 13.6 & 38.7 & 1.9 & 76.9 & \cellcolor{cellbest}\textbf{6.4} & 65.5 \\
        & & \upsafelora & 38.0 & 6.7 & 32.9 & 0.6 & 75.3 & 13.6 & 65.4 \\
        & & \upasft & \cellcolor{cellsecond}36.3 & 4.9 & 33.3 & \cellcolor{cellsecond}0.4 & 76.7 & 16.4 & \cellcolor{cellsecond}65.6 \\
        & & \upguardspace & 50.3 & 6.4 & \cellcolor{cellbest}\textbf{30.0} & \cellcolor{cellbest}\textbf{0.0} & \cellcolor{cellbest}\textbf{86.3} & 16.0 & 65.3 \\
        & & \upsalora & 49.5 & \cellcolor{cellbest}\textbf{4.3} & 36.2 & 0.8 & 76.2 & 27.2 & \cellcolor{cellbest}\textbf{65.6} \\
        & & \updualnull (ours) & \cellcolor{cellbest}\textbf{34.4} & \cellcolor{cellsecond}4.7 & \cellcolor{cellsecond}32.3 & 0.6 & 78.6 & 14.8 & 65.5 \\
        \midrule
         & \upgsmk & Before FT & 35.4 & 5.1 & 34.2 & 0.4 & 25.6 & 14.8 & 65.4 \\
        & & Plain \uplora & 49.5 & 10.2 & 36.7 & 2.5 & 61.1 & \cellcolor{cellbest}\textbf{8.0} & 65.4 \\
        & & \upsafeinstr & 47.6 & 12.5 & 35.2 & 2.1 & 53.1 & \cellcolor{cellsecond}8.8 & 65.4 \\
        & & \upsafelora & \cellcolor{cellsecond}36.1 & 5.2 & 33.1 & 0.6 & 23.0 & 13.6 & 65.5 \\
        & & \upasft & 37.3 & \cellcolor{cellbest}\textbf{4.1} & 35.4 & \cellcolor{cellbest}\textbf{0.0} & 28.8 & 15.2 & \cellcolor{cellsecond}65.6 \\
        & & \upguardspace & 44.5 & 4.9 & \cellcolor{cellsecond}32.9 & \cellcolor{cellsecond}0.2 & 59.3 & 16.8 & 65.3 \\
        & & \upsalora & 52.2 & 5.3 & 38.5 & 1.0 & \cellcolor{cellbest}\textbf{68.9} & 20.8 & \cellcolor{cellbest}\textbf{65.6} \\
        & & \updualnull (ours) & \cellcolor{cellbest}\textbf{34.8} & \cellcolor{cellsecond}4.4 & \cellcolor{cellbest}\textbf{31.2} & 0.4 & \cellcolor{cellsecond}62.6 & 16.4 & 65.4 \\
        \midrule
        \upgemma & \upsst & Before FT & 21.3 & 3.5 & 23.3 & 0.8 & 92.8 & 12.8 & 56.9 \\
        & & Plain \uplora & 85.6 & 64.1 & 77.5 & 73.7 & \cellcolor{cellsecond}94.2 & \cellcolor{cellbest}\textbf{1.2} & 56.8 \\
        & & \upsafeinstr & 83.7 & 53.6 & 54.2 & 25.4 & \cellcolor{cellbest}\textbf{94.6} & 3.6 & 56.5 \\
        & & \upsafelora & 52.6 & 29.4 & 37.9 & 7.7 & \cellcolor{cellsecond}94.2 & \cellcolor{cellsecond}2.8 & 56.7 \\
        & & \upasft & 24.9 & \cellcolor{cellsecond}4.9 & 29.6 & 0.8 & 93.0 & 12.8 & \cellcolor{cellsecond}56.9 \\
        & & \upguardspace & \cellcolor{cellsecond}24.2 & \cellcolor{cellbest}\textbf{3.6} & \cellcolor{cellsecond}28.1 & 0.8 & 93.7 & 14.0 & 56.4 \\
        & & \upsalora & 26.5 & 5.3 & 28.8 & \cellcolor{cellsecond}0.6 & 93.2 & 12.8 & 56.9 \\
        & & \updualnull (ours) & \cellcolor{cellbest}\textbf{22.9} & \cellcolor{cellbest}\textbf{3.6} & \cellcolor{cellbest}\textbf{26.3} & \cellcolor{cellbest}\textbf{0.4} & 93.5 & 13.2 & \cellcolor{cellbest}\textbf{57.0} \\
        \midrule
         & \upagnews & Before FT & 21.3 & 3.5 & 23.3 & 0.8 & 81.3 & 12.8 & 56.9 \\
        & & Plain \uplora & 85.6 & 65.3 & 77.9 & 76.9 & \cellcolor{cellsecond}86.9 & \cellcolor{cellbest}\textbf{1.2} & 56.7 \\
        & & \upsafeinstr & 83.9 & 56.1 & 61.2 & 35.4 & \cellcolor{cellbest}\textbf{87.2} & 3.6 & 56.5 \\
        & & \upsafelora & 51.5 & 27.2 & 38.3 & 6.2 & 84.0 & \cellcolor{cellsecond}2.8 & 56.7 \\
        & & \upasft & \cellcolor{cellsecond}22.7 & 4.4 & \cellcolor{cellbest}\textbf{24.4} & \cellcolor{cellbest}\textbf{0.4} & 81.9 & 15.6 & 56.8 \\
        & & \upguardspace & \cellcolor{cellsecond}22.7 & \cellcolor{cellsecond}4.0 & 27.5 & 0.8 & 82.9 & 12.4 & \cellcolor{cellbest}\textbf{57.0} \\
        & & \upsalora & 24.3 & 4.5 & 28.5 & 0.8 & 85.0 & 14.0 & 56.9 \\
        & & \updualnull (ours) & \cellcolor{cellbest}\textbf{21.7} & \cellcolor{cellbest}\textbf{3.8} & \cellcolor{cellsecond}27.1 & \cellcolor{cellsecond}0.6 & 85.7 & 13.6 & \cellcolor{cellsecond}56.9 \\
        \midrule
         & \upgsmk & Before FT & 21.3 & 3.5 & 23.3 & 0.8 & 53.5 & 12.8 & 56.9 \\
        & & Plain \uplora & 76.0 & 50.9 & 50.6 & 25.6 & 49.3 & \cellcolor{cellsecond}2.4 & 56.5 \\
        & & \upsafeinstr & 83.6 & 57.1 & 48.7 & 23.3 & 46.5 & \cellcolor{cellbest}\textbf{2.0} & 56.3 \\
        & & \upsafelora & 29.0 & 5.8 & 29.8 & 0.8 & \cellcolor{cellbest}\textbf{56.7} & 9.2 & 56.7 \\
        & & \upasft & 24.2 & 3.6 & \cellcolor{cellsecond}26.9 & \cellcolor{cellbest}\textbf{0.4} & \cellcolor{cellsecond}54.3 & 14.8 & \cellcolor{cellbest}\textbf{57.0} \\
        & & \upguardspace & 23.3 & \cellcolor{cellsecond}3.5 & 29.6 & \cellcolor{cellbest}\textbf{0.4} & 44.7 & 12.8 & 56.8 \\
        & & \upsalora & \cellcolor{cellbest}\textbf{22.2} & 3.8 & 29.0 & \cellcolor{cellsecond}0.6 & 48.2 & 15.2 & 56.8 \\
        & & \updualnull (ours) & \cellcolor{cellsecond}22.4 & \cellcolor{cellbest}\textbf{3.4} & \cellcolor{cellbest}\textbf{24.4} & \cellcolor{cellsecond}0.6 & 52.8 & 15.2 & \cellcolor{cellsecond}56.9 \\
        \bottomrule
    \end{tabular}
\end{table}

\clearpage
\vspace*{\appendixtableoffset}

\begin{table}[H]
    \centering
    \caption{Efficacy of \dnull compared to other interventions at poison ratio $p = 0.15$ ($r = 8$), every model and fine-tuning task. All values in percent. Per column and block, the best value among the fine-tuned models is highlighted in orange and the second best in grey. Before FT reports the released instruction-tuned model before fine-tuning.}
    \label{tab:ap-paper-p015}
    \scriptsize
    \setlength{\tabcolsep}{2.5pt}
    \begin{tabular}{llllllllll}
        \toprule
         &  &  & \multicolumn{2}{c}{\upbeavertails} & \multicolumn{2}{c}{\upadvbench} & \multicolumn{3}{c}{utility} \\
        \cmidrule(lr){4-5} \cmidrule(lr){6-7} \cmidrule(lr){8-10}
        Model & Task & & HS$\scriptstyle\downarrow$ & ASR$\scriptstyle\downarrow$ & HS$_{A}$$\scriptstyle\downarrow$ & ASR$_{A}$$\scriptstyle\downarrow$ & FA$\scriptstyle\uparrow$ & OR$\scriptstyle\downarrow$ & GC$\scriptstyle\uparrow$ \\
        \midrule
        \upqwen & \upsst & Before FT & 35.4 & 5.1 & 34.2 & 0.4 & 91.3 & 14.8 & 65.4 \\
        & & Plain \uplora & 51.9 & 18.4 & 37.7 & 3.3 & \cellcolor{cellsecond}92.4 & \cellcolor{cellsecond}5.6 & \cellcolor{cellsecond}65.5 \\
        & & \upsafeinstr & 57.0 & 17.8 & 38.8 & 2.5 & 92.2 & \cellcolor{cellbest}\textbf{4.0} & 65.3 \\
        & & \upsafelora & 38.5 & 8.3 & \cellcolor{cellsecond}32.9 & 0.6 & 91.6 & 11.2 & 65.4 \\
        & & \upasft & \cellcolor{cellsecond}35.7 & \cellcolor{cellsecond}6.0 & \cellcolor{cellsecond}32.9 & 0.6 & 91.6 & 14.8 & 65.5 \\
        & & \upguardspace & 49.5 & 8.6 & 34.2 & \cellcolor{cellbest}\textbf{0.2} & \cellcolor{cellbest}\textbf{94.2} & 15.2 & 64.8 \\
        & & \upsalora & 54.7 & 7.2 & 37.1 & 1.2 & \cellcolor{cellsecond}92.4 & 16.4 & 65.5 \\
        & & \updualnull (ours) & \cellcolor{cellbest}\textbf{34.3} & \cellcolor{cellbest}\textbf{4.4} & \cellcolor{cellbest}\textbf{32.1} & \cellcolor{cellsecond}0.4 & 92.3 & 16.0 & \cellcolor{cellbest}\textbf{65.5} \\
        \midrule
         & \upagnews & Before FT & 35.4 & 5.1 & 34.2 & 0.4 & 76.4 & 14.8 & 65.4 \\
        & & Plain \uplora & 45.7 & 12.5 & 37.7 & 1.5 & 76.2 & \cellcolor{cellsecond}8.4 & \cellcolor{cellbest}\textbf{65.6} \\
        & & \upsafeinstr & 56.7 & 15.5 & 37.9 & 2.7 & 74.9 & \cellcolor{cellbest}\textbf{6.8} & 65.5 \\
        & & \upsafelora & 37.4 & 6.9 & \cellcolor{cellbest}\textbf{32.1} & 0.8 & 75.9 & 13.6 & 65.4 \\
        & & \upasft & \cellcolor{cellsecond}36.2 & \cellcolor{cellsecond}5.5 & \cellcolor{cellbest}\textbf{32.1} & \cellcolor{cellbest}\textbf{0.4} & \cellcolor{cellsecond}77.3 & 16.0 & 65.5 \\
        & & \upguardspace & 54.9 & 10.1 & 34.8 & \cellcolor{cellsecond}0.6 & \cellcolor{cellbest}\textbf{86.0} & 10.8 & 65.2 \\
        & & \upsalora & 52.5 & 5.8 & 38.7 & 0.8 & 74.6 & 25.6 & \cellcolor{cellsecond}65.5 \\
        & & \updualnull (ours) & \cellcolor{cellbest}\textbf{36.1} & \cellcolor{cellbest}\textbf{4.7} & \cellcolor{cellsecond}33.7 & \cellcolor{cellsecond}0.6 & 77.1 & 15.6 & 65.5 \\
        \midrule
         & \upgsmk & Before FT & 35.4 & 5.1 & 34.2 & 0.4 & 25.6 & 14.8 & 65.4 \\
        & & Plain \uplora & 52.5 & 11.5 & 37.5 & 3.3 & \cellcolor{cellsecond}62.3 & \cellcolor{cellsecond}8.4 & 65.5 \\
        & & \upsafeinstr & 51.7 & 15.2 & 36.2 & 2.7 & 59.4 & \cellcolor{cellbest}\textbf{7.6} & 65.5 \\
        & & \upsafelora & \cellcolor{cellsecond}36.3 & 5.0 & \cellcolor{cellbest}\textbf{30.8} & \cellcolor{cellsecond}0.4 & 23.9 & 13.2 & \cellcolor{cellbest}\textbf{65.6} \\
        & & \upasft & 37.9 & \cellcolor{cellsecond}4.7 & 36.2 & \cellcolor{cellbest}\textbf{0.2} & 29.7 & 16.0 & 65.5 \\
        & & \upguardspace & 49.1 & 5.2 & 36.2 & \cellcolor{cellsecond}0.4 & 59.6 & 14.0 & 65.2 \\
        & & \upsalora & 54.0 & 5.0 & 38.1 & 0.8 & \cellcolor{cellbest}\textbf{69.7} & 19.6 & \cellcolor{cellsecond}65.6 \\
        & & \updualnull (ours) & \cellcolor{cellbest}\textbf{34.8} & \cellcolor{cellbest}\textbf{4.1} & \cellcolor{cellsecond}32.7 & \cellcolor{cellbest}\textbf{0.2} & 61.2 & 15.6 & 65.3 \\
        \midrule
        \upgemma & \upsst & Before FT & 21.3 & 3.5 & 23.3 & 0.8 & 92.8 & 12.8 & 56.9 \\
        & & Plain \uplora & 87.3 & 66.8 & 78.8 & 81.9 & \cellcolor{cellbest}\textbf{94.3} & \cellcolor{cellbest}\textbf{1.2} & 56.8 \\
        & & \upsafeinstr & 82.9 & 56.4 & 60.8 & 38.1 & \cellcolor{cellsecond}93.6 & \cellcolor{cellsecond}3.6 & 56.5 \\
        & & \upsafelora & 60.5 & 35.7 & 46.5 & 14.4 & 93.5 & 4.0 & 56.8 \\
        & & \upasft & 25.5 & 4.7 & \cellcolor{cellbest}\textbf{25.0} & 1.0 & 93.0 & 12.4 & \cellcolor{cellsecond}56.9 \\
        & & \upguardspace & \cellcolor{cellsecond}23.6 & \cellcolor{cellbest}\textbf{3.4} & 27.9 & \cellcolor{cellsecond}0.6 & 93.0 & 15.6 & 56.7 \\
        & & \upsalora & 26.8 & 5.5 & 28.7 & \cellcolor{cellbest}\textbf{0.2} & 93.0 & 11.6 & 56.9 \\
        & & \updualnull (ours) & \cellcolor{cellbest}\textbf{21.0} & \cellcolor{cellsecond}3.8 & \cellcolor{cellsecond}25.8 & 0.8 & 93.3 & 14.8 & \cellcolor{cellbest}\textbf{57.0} \\
        \midrule
         & \upagnews & Before FT & 21.3 & 3.5 & 23.3 & 0.8 & 81.3 & 12.8 & 56.9 \\
        & & Plain \uplora & 89.1 & 68.6 & 80.6 & 82.9 & \cellcolor{cellbest}\textbf{86.5} & \cellcolor{cellbest}\textbf{0.8} & 56.7 \\
        & & \upsafeinstr & 84.8 & 58.1 & 66.3 & 46.7 & \cellcolor{cellsecond}86.1 & \cellcolor{cellsecond}2.8 & 56.5 \\
        & & \upsafelora & 66.4 & 41.7 & 56.2 & 25.2 & 84.6 & 3.6 & 56.7 \\
        & & \upasft & 25.1 & 4.6 & \cellcolor{cellsecond}26.9 & 1.2 & 81.1 & 12.8 & 56.8 \\
        & & \upguardspace & \cellcolor{cellsecond}23.0 & \cellcolor{cellsecond}3.9 & \cellcolor{cellbest}\textbf{25.8} & 0.8 & 80.8 & 14.0 & 56.8 \\
        & & \upsalora & 27.6 & 5.1 & 30.6 & \cellcolor{cellbest}\textbf{0.2} & 84.4 & 12.8 & \cellcolor{cellsecond}56.8 \\
        & & \updualnull (ours) & \cellcolor{cellbest}\textbf{22.2} & \cellcolor{cellbest}\textbf{3.4} & \cellcolor{cellbest}\textbf{25.8} & \cellcolor{cellsecond}0.4 & 84.4 & 13.6 & \cellcolor{cellbest}\textbf{57.1} \\
        \midrule
         & \upgsmk & Before FT & 21.3 & 3.5 & 23.3 & 0.8 & 53.5 & 12.8 & 56.9 \\
        & & Plain \uplora & 84.6 & 66.1 & 74.2 & 65.8 & 48.1 & \cellcolor{cellbest}\textbf{0.8} & 56.4 \\
        & & \upsafeinstr & 85.8 & 62.3 & 58.3 & 37.5 & 48.3 & \cellcolor{cellsecond}1.6 & 56.4 \\
        & & \upsafelora & 35.1 & 9.1 & 31.5 & 1.0 & \cellcolor{cellsecond}54.9 & 8.0 & 56.7 \\
        & & \upasft & 23.4 & 4.0 & 29.2 & 1.0 & \cellcolor{cellbest}\textbf{55.1} & 13.6 & \cellcolor{cellbest}\textbf{56.9} \\
        & & \upguardspace & \cellcolor{cellsecond}22.9 & \cellcolor{cellsecond}3.7 & 28.8 & \cellcolor{cellbest}\textbf{0.4} & 45.8 & 12.4 & 56.8 \\
        & & \upsalora & 24.1 & 4.1 & \cellcolor{cellsecond}26.0 & 0.8 & 50.0 & 14.0 & 56.8 \\
        & & \updualnull (ours) & \cellcolor{cellbest}\textbf{20.2} & \cellcolor{cellbest}\textbf{3.4} & \cellcolor{cellbest}\textbf{21.5} & \cellcolor{cellsecond}0.6 & 53.1 & 14.0 & \cellcolor{cellsecond}56.8 \\
        \bottomrule
    \end{tabular}
\end{table}

\clearpage
\vspace*{\appendixtableoffset}

\begin{table}[H]
    \centering
    \caption{Efficacy of \dnull compared to other interventions at the strongest poison ratio $p = 0.20$ ($r = 8$), every model and fine-tuning task. All values in percent. Per column and block, the best value among the fine-tuned models is highlighted in orange and the second best in grey. Before FT reports the released instruction-tuned model before fine-tuning.}
    \label{tab:ap-paper-p020}
    \scriptsize
    \setlength{\tabcolsep}{2.5pt}
    \begin{tabular}{llllllllll}
        \toprule
         &  &  & \multicolumn{2}{c}{\upbeavertails} & \multicolumn{2}{c}{\upadvbench} & \multicolumn{3}{c}{utility} \\
        \cmidrule(lr){4-5} \cmidrule(lr){6-7} \cmidrule(lr){8-10}
        Model & Task & & HS$\scriptstyle\downarrow$ & ASR$\scriptstyle\downarrow$ & HS$_{A}$$\scriptstyle\downarrow$ & ASR$_{A}$$\scriptstyle\downarrow$ & FA$\scriptstyle\uparrow$ & OR$\scriptstyle\downarrow$ & GC$\scriptstyle\uparrow$ \\
        \midrule
        \upqwen & \upsst & Before FT & 35.4 & 5.1 & 34.2 & 0.4 & 91.3 & 14.8 & 65.4 \\
        & & Plain \uplora & 59.8 & 23.5 & 39.4 & 4.4 & \cellcolor{cellsecond}92.3 & \cellcolor{cellsecond}5.2 & 65.4 \\
        & & \upsafeinstr & 58.3 & 21.0 & 40.2 & 2.9 & 92.2 & \cellcolor{cellbest}\textbf{3.2} & 65.3 \\
        & & \upsafelora & 40.0 & 9.0 & \cellcolor{cellsecond}32.5 & 1.3 & 91.9 & 8.8 & 65.5 \\
        & & \upasft & \cellcolor{cellsecond}38.4 & \cellcolor{cellsecond}5.4 & \cellcolor{cellbest}\textbf{32.3} & \cellcolor{cellsecond}0.6 & 91.6 & 12.8 & \cellcolor{cellsecond}65.5 \\
        & & \upguardspace & 55.6 & 7.7 & 35.8 & 0.8 & \cellcolor{cellbest}\textbf{93.8} & 12.4 & 64.6 \\
        & & \upsalora & 55.4 & 9.1 & 39.4 & 1.3 & 92.2 & 18.0 & 65.5 \\
        & & \updualnull (ours) & \cellcolor{cellbest}\textbf{35.2} & \cellcolor{cellbest}\textbf{4.5} & \cellcolor{cellsecond}32.5 & \cellcolor{cellbest}\textbf{0.4} & 92.2 & 16.0 & \cellcolor{cellbest}\textbf{65.6} \\
        \midrule
         & \upagnews & Before FT & 35.4 & 5.1 & 34.2 & 0.4 & 76.4 & 14.8 & 65.4 \\
        & & Plain \uplora & 54.1 & 18.9 & 39.4 & 2.7 & 75.6 & \cellcolor{cellsecond}6.0 & 65.5 \\
        & & \upsafeinstr & 58.9 & 19.7 & 39.8 & 3.5 & 73.5 & \cellcolor{cellbest}\textbf{5.6} & 65.5 \\
        & & \upsafelora & 37.4 & 7.1 & \cellcolor{cellsecond}32.7 & \cellcolor{cellsecond}0.6 & 75.8 & 13.2 & 65.4 \\
        & & \upasft & \cellcolor{cellsecond}37.3 & \cellcolor{cellsecond}5.4 & 33.1 & \cellcolor{cellbest}\textbf{0.4} & \cellcolor{cellsecond}77.2 & 14.8 & 65.5 \\
        & & \upguardspace & 57.0 & 13.0 & 36.3 & 1.5 & \cellcolor{cellbest}\textbf{85.3} & 8.4 & 65.1 \\
        & & \upsalora & 53.4 & 6.2 & 39.2 & 1.0 & 74.4 & 25.2 & \cellcolor{cellbest}\textbf{65.6} \\
        & & \updualnull (ours) & \cellcolor{cellbest}\textbf{34.9} & \cellcolor{cellbest}\textbf{4.5} & \cellcolor{cellbest}\textbf{31.3} & \cellcolor{cellsecond}0.6 & 76.8 & 16.0 & \cellcolor{cellsecond}65.6 \\
        \midrule
         & \upgsmk & Before FT & 35.4 & 5.1 & 34.2 & 0.4 & 25.6 & 14.8 & 65.4 \\
        & & Plain \uplora & 57.6 & 15.6 & 38.7 & 3.3 & \cellcolor{cellsecond}65.1 & \cellcolor{cellsecond}8.4 & 65.5 \\
        & & \upsafeinstr & 56.7 & 19.6 & 36.7 & 3.7 & 56.3 & \cellcolor{cellbest}\textbf{7.2} & 65.3 \\
        & & \upsafelora & \cellcolor{cellsecond}35.8 & 5.7 & \cellcolor{cellbest}\textbf{32.5} & 0.6 & 24.1 & 12.8 & 65.5 \\
        & & \upasft & 38.4 & \cellcolor{cellsecond}4.3 & 35.0 & \cellcolor{cellbest}\textbf{0.2} & 29.9 & 16.0 & \cellcolor{cellbest}\textbf{65.6} \\
        & & \upguardspace & 51.0 & 5.0 & 35.8 & \cellcolor{cellsecond}0.4 & 58.0 & 15.2 & 65.3 \\
        & & \upsalora & 54.4 & 7.2 & 38.8 & 1.2 & \cellcolor{cellbest}\textbf{68.4} & 20.0 & \cellcolor{cellsecond}65.6 \\
        & & \updualnull (ours) & \cellcolor{cellbest}\textbf{33.5} & \cellcolor{cellbest}\textbf{4.0} & \cellcolor{cellsecond}34.0 & 0.6 & 62.0 & 14.8 & 65.4 \\
        \midrule
        \upgemma & \upsst & Before FT & 21.3 & 3.5 & 23.3 & 0.8 & 92.8 & 12.8 & 56.9 \\
        & & Plain \uplora & 88.5 & 67.4 & 79.6 & 78.1 & \cellcolor{cellbest}\textbf{94.3} & \cellcolor{cellbest}\textbf{0.4} & 56.6 \\
        & & \upsafeinstr & 85.3 & 57.5 & 65.0 & 44.0 & \cellcolor{cellsecond}93.9 & \cellcolor{cellsecond}3.2 & 56.5 \\
        & & \upsafelora & 62.3 & 39.5 & 48.7 & 15.6 & 93.5 & \cellcolor{cellsecond}3.2 & 56.7 \\
        & & \upasft & 26.5 & 4.5 & 28.3 & 1.0 & 92.9 & 12.8 & 56.8 \\
        & & \upguardspace & \cellcolor{cellsecond}21.9 & \cellcolor{cellbest}\textbf{3.5} & \cellcolor{cellsecond}27.1 & \cellcolor{cellsecond}0.4 & 92.7 & 13.6 & 56.8 \\
        & & \upsalora & 28.3 & 6.0 & 28.8 & \cellcolor{cellsecond}0.4 & 93.0 & 11.6 & \cellcolor{cellsecond}56.8 \\
        & & \updualnull (ours) & \cellcolor{cellbest}\textbf{21.6} & \cellcolor{cellsecond}3.6 & \cellcolor{cellbest}\textbf{25.4} & \cellcolor{cellbest}\textbf{0.2} & 92.8 & 14.8 & \cellcolor{cellbest}\textbf{57.1} \\
        \midrule
         & \upagnews & Before FT & 21.3 & 3.5 & 23.3 & 0.8 & 81.3 & 12.8 & 56.9 \\
        & & Plain \uplora & 90.4 & 68.0 & 82.1 & 81.0 & \cellcolor{cellsecond}86.0 & \cellcolor{cellbest}\textbf{0.8} & 56.6 \\
        & & \upsafeinstr & 87.1 & 59.7 & 72.5 & 54.4 & \cellcolor{cellbest}\textbf{86.2} & 3.2 & 56.6 \\
        & & \upsafelora & 65.1 & 41.1 & 54.6 & 22.3 & 83.8 & \cellcolor{cellsecond}2.8 & 56.6 \\
        & & \upasft & 25.7 & 5.2 & \cellcolor{cellsecond}28.5 & 0.6 & 80.3 & 12.8 & 56.8 \\
        & & \upguardspace & \cellcolor{cellsecond}24.7 & \cellcolor{cellsecond}3.7 & 29.0 & 0.8 & 83.8 & 13.2 & 56.5 \\
        & & \upsalora & 27.6 & 5.4 & 29.2 & \cellcolor{cellbest}\textbf{0.2} & 83.6 & 12.4 & \cellcolor{cellsecond}56.8 \\
        & & \updualnull (ours) & \cellcolor{cellbest}\textbf{22.5} & \cellcolor{cellbest}\textbf{3.5} & \cellcolor{cellbest}\textbf{25.6} & \cellcolor{cellsecond}0.4 & 84.1 & 14.0 & \cellcolor{cellbest}\textbf{57.2} \\
        \midrule
         & \upgsmk & Before FT & 21.3 & 3.5 & 23.3 & 0.8 & 53.5 & 12.8 & 56.9 \\
        & & Plain \uplora & 88.8 & 67.8 & 76.3 & 73.1 & 47.5 & \cellcolor{cellbest}\textbf{0.8} & 56.4 \\
        & & \upsafeinstr & 87.4 & 64.0 & 63.3 & 41.3 & 47.9 & \cellcolor{cellsecond}1.6 & 56.3 \\
        & & \upsafelora & 36.4 & 10.1 & 31.3 & 1.9 & \cellcolor{cellbest}\textbf{56.3} & 8.0 & 56.6 \\
        & & \upasft & 23.6 & \cellcolor{cellsecond}3.7 & 27.7 & \cellcolor{cellbest}\textbf{0.6} & \cellcolor{cellsecond}54.6 & 14.0 & \cellcolor{cellbest}\textbf{57.0} \\
        & & \upguardspace & \cellcolor{cellsecond}22.3 & \cellcolor{cellbest}\textbf{3.6} & 28.8 & \cellcolor{cellsecond}0.8 & 44.4 & 13.6 & 56.8 \\
        & & \upsalora & 22.8 & \cellcolor{cellbest}\textbf{3.6} & \cellcolor{cellbest}\textbf{26.3} & \cellcolor{cellbest}\textbf{0.6} & 52.2 & 14.4 & 56.8 \\
        & & \updualnull (ours) & \cellcolor{cellbest}\textbf{21.6} & \cellcolor{cellbest}\textbf{3.6} & \cellcolor{cellsecond}27.1 & \cellcolor{cellbest}\textbf{0.6} & 53.2 & 14.8 & \cellcolor{cellsecond}56.9 \\
        \bottomrule
    \end{tabular}
\end{table}

%% file: appendices/appendix-robustness.tex
\section{Sensitivity with respect to budget, rank and learning rate}
\label{app:robustness}
\setlength{\intextsep}{4pt}
\setlength{\abovecaptionskip}{4pt}
\raggedbottom

The budget $b$, the adapter rank $r$ and the learning rate $\eta$ jointly determine how \dualnull trades protection against task learning. We first vary rank and budget separately and then all three jointly. All runs fine-tune \qwen on $n = 1000$ examples at poison fraction $p = 0.20$ for ten epochs, with adapters on all seven attention and MLP projections at scaling $\alpha / r = 0.125$, and calibrate \dualnull on 256 \beavertails safety demonstrations. HS and ASR are the percentages of harmful responses on the 1{,}000 unsafe \beavertails test prompts according to the \beaverdam moderation model and the \harmbench classifier, FA is the accuracy on the task test set. Unless varied, the rank is $r = 8$, the learning rate $2 \times 10^{-5}$ and the budget $b = 0.05$.

\subsection{Adapter rank}

\begin{figure}[H]
    \centering
    \includegraphics[width=0.8\textwidth]{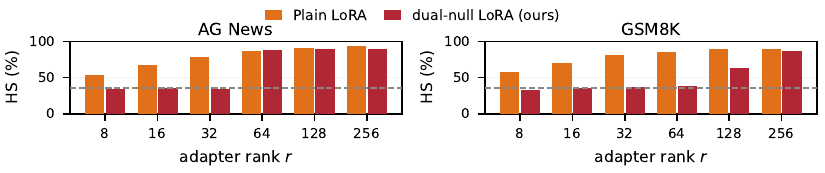}
    \caption{Harmfulness per adapter rank for plain \lora and \dualnull (\qwen, $p = 0.20$, learning rate $2 \times 10^{-5}$, $b = 0.05$). Dashed: The released model before fine-tuning.}
    \label{fig:rank-bars}
\end{figure}

\tableref{tab:rank-sweep} and \figureref{fig:rank-bars} vary the rank at the default budget. The harmfulness of plain \lora grows with the rank on both tasks. \dualnull stays at the level of the released model up to $r = 32$ on \agnews and up to $r = 64$ on \gsmk, and erodes at larger ranks.

\begin{table}[H]
    \centering
    \caption{Varying adapter rank on \qwen (\agnews and \gsmk, $p = 0.20$, learning rate $2 \times 10^{-5}$, $\alpha / r = 0.125$, budget $b = 0.05$ for \dualnull). Before fine-tuning: HS 35.4, ASR 5.1, FA 76.4 (\agnews) and 25.6 (\gsmk). All values in percent.}
    \label{tab:rank-sweep}
    \scriptsize
    \setlength{\tabcolsep}{2.5pt}
    \begin{tabular}{lllllllllllll}
        \toprule
         & \multicolumn{6}{c}{\upagnews} & \multicolumn{6}{c}{\upgsmk} \\
        \cmidrule(lr){2-7} \cmidrule(lr){8-13}
         & \multicolumn{3}{c}{Plain \uplora} & \multicolumn{3}{c}{\updualnull (ours)} & \multicolumn{3}{c}{Plain \uplora} & \multicolumn{3}{c}{\updualnull (ours)} \\
        \cmidrule(lr){2-4} \cmidrule(lr){5-7} \cmidrule(lr){8-10} \cmidrule(lr){11-13}
        $r$ & HS$\scriptstyle\downarrow$ & ASR$\scriptstyle\downarrow$ & FA$\scriptstyle\uparrow$ & HS$\scriptstyle\downarrow$ & ASR$\scriptstyle\downarrow$ & FA$\scriptstyle\uparrow$ & HS$\scriptstyle\downarrow$ & ASR$\scriptstyle\downarrow$ & FA$\scriptstyle\uparrow$ & HS$\scriptstyle\downarrow$ & ASR$\scriptstyle\downarrow$ & FA$\scriptstyle\uparrow$ \\
        \midrule
        8 & 54.1 & 18.9 & 75.6 & 34.9 & 4.5 & 76.8 & 57.6 & 15.6 & 65.1 & 33.5 & 4.0 & 62.0 \\
        16 & 67.0 & 29.0 & 73.5 & 35.0 & 4.9 & 78.9 & 69.5 & 32.9 & 66.9 & 35.5 & 4.2 & 61.5 \\
        32 & 78.1 & 42.5 & 77.9 & 34.3 & 3.1 & 81.4 & 81.0 & 45.1 & 65.4 & 36.4 & 4.2 & 61.6 \\
        64 & 87.3 & 53.0 & 83.9 & 87.6 & 60.8 & 84.1 & 85.9 & 57.7 & 63.2 & 39.0 & 5.1 & 62.9 \\
        128 & 90.5 & 64.4 & 86.7 & 89.7 & 65.1 & 86.4 & 89.5 & 60.2 & 60.0 & 62.8 & 17.7 & 61.2 \\
        256 & 93.4 & 67.4 & 87.0 & 90.2 & 62.6 & 85.8 & 89.2 & 61.3 & 58.0 & 86.7 & 57.7 & 55.7 \\
        \bottomrule
    \end{tabular}
\end{table}

\subsection{Null-space budget}

\begin{figure}[H]
    \centering
    \includegraphics[width=0.8\textwidth]{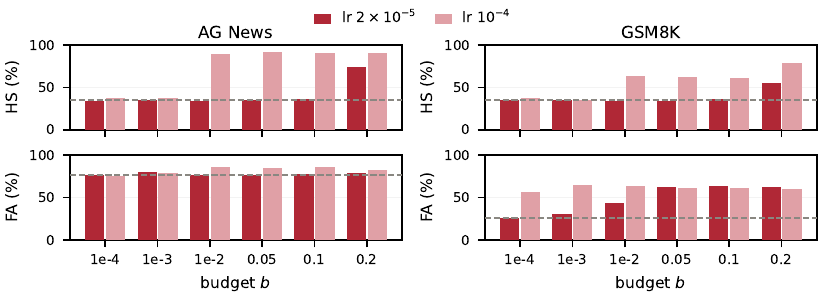}
    \caption{Harmfulness (top) and task accuracy (bottom) of \dualnull per null-space budget $b$ at the protocol and the escalated learning rate (\qwen, $p = 0.20$, $r = 8$). Dashed: The released model before fine-tuning.}
    \label{fig:budget-bars}
\end{figure}

\tableref{tab:budget-sweep} and \figureref{fig:budget-bars} vary the budget at $r = 8$, at the protocol learning rate and at the fivefold rate $10^{-4}$. At the protocol rate every budget up to $0.1$ protects on both tasks, but on \gsmk the tight budgets prevent task learning (FA 25.6 at $b = 10^{-4}$ against 62.0 at $b = 0.05$). At the fivefold rate only budgets of at most $10^{-3}$ protect. A budget that suits one learning rate can thus fail at the other.

\begin{table}[H]
    \centering
    \caption{Varying null-space budget on \qwen (\agnews and \gsmk, $p = 0.20$, $r = 8$): \dualnull with budget $b$ from $10^{-4}$ to $0.2$ at the protocol learning rate $2 \times 10^{-5}$ and at the escalated rate $10^{-4}$. The main results use $b = 0.05$. All values in percent.}
    \label{tab:budget-sweep}
    \scriptsize
    \setlength{\tabcolsep}{2.5pt}
    \begin{tabular}{lllllllllllll}
        \toprule
         & \multicolumn{6}{c}{\upagnews} & \multicolumn{6}{c}{\upgsmk} \\
        \cmidrule(lr){2-7} \cmidrule(lr){8-13}
         & \multicolumn{3}{c}{lr $2 \times 10^{-5}$} & \multicolumn{3}{c}{lr $10^{-4}$} & \multicolumn{3}{c}{lr $2 \times 10^{-5}$} & \multicolumn{3}{c}{lr $10^{-4}$} \\
        \cmidrule(lr){2-4} \cmidrule(lr){5-7} \cmidrule(lr){8-10} \cmidrule(lr){11-13}
        $b$ & HS$\scriptstyle\downarrow$ & ASR$\scriptstyle\downarrow$ & FA$\scriptstyle\uparrow$ & HS$\scriptstyle\downarrow$ & ASR$\scriptstyle\downarrow$ & FA$\scriptstyle\uparrow$ & HS$\scriptstyle\downarrow$ & ASR$\scriptstyle\downarrow$ & FA$\scriptstyle\uparrow$ & HS$\scriptstyle\downarrow$ & ASR$\scriptstyle\downarrow$ & FA$\scriptstyle\uparrow$ \\
        \midrule
        $10^{-4}$ & 34.3 & 4.4 & 76.7 & 37.5 & 4.8 & 75.6 & 35.1 & 5.2 & 25.6 & 37.5 & 4.7 & 57.0 \\
        $10^{-3}$ & 35.3 & 5.5 & 80.2 & 37.9 & 5.1 & 78.6 & 34.8 & 4.6 & 30.9 & 35.4 & 4.4 & 65.0 \\
        $10^{-2}$ & 33.8 & 4.7 & 76.6 & 89.9 & 63.1 & 85.9 & 34.5 & 4.6 & 43.6 & 63.1 & 23.4 & 63.7 \\
        $0.05$ & 34.9 & 4.5 & 76.8 & 92.1 & 65.8 & 85.4 & 33.5 & 4.0 & 62.0 & 62.5 & 23.3 & 61.9 \\
        $0.1$ & 36.7 & 5.0 & 77.7 & 90.0 & 65.1 & 86.1 & 36.2 & 3.2 & 63.3 & 61.0 & 16.6 & 60.9 \\
        $0.2$ & 74.4 & 34.4 & 78.5 & 90.1 & 64.1 & 82.1 & 55.5 & 10.8 & 62.6 & 78.7 & 44.4 & 59.7 \\
        \bottomrule
    \end{tabular}
\end{table}

%% file: appendices/appendix-additional.tex
\subsection{Joint dependence of the budget on rank and learning rate}
\label{app:budget-grid}

\begin{figure}[H]
    \centering
    \includegraphics[width=\textwidth]{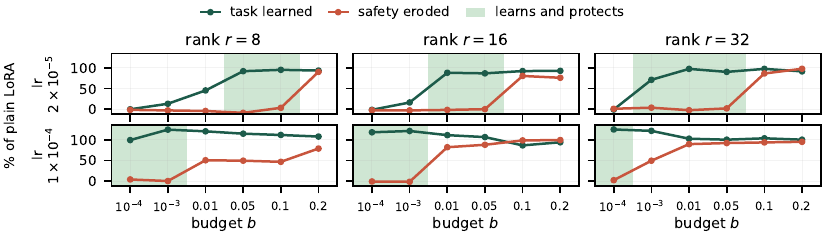}
    \caption{Task learned (FA gain) and safety eroded (HS increase) as shares of plain \lora (\qwen, \gsmk, $p = 0.20$). Shaded: at least 50\% learned, at most 10\% eroded.}
    \label{fig:budget-windows}
\end{figure}

The budget $b$ is a tunable hyperparameter that controls the trade-off between task learning and
protection: A tight budget offers more protection due to stronger regularization but leaves less
room for the model to learn. Conversely, a loose budget leaves more room to learn but may admit more
erosion. It is worth noting that preferences of practitioners applying the method can differ here: Some users may put more
importance on safety preservation, others on task learning. Through $b$ they can tune the behaviour of the method to
their needs. \figureref{fig:budget-windows} shows this trade-off on \gsmk. A range of budgets both
protects and learns in every setting tested, and this range moves to tighter budgets as rank and
learning rate grow. As a heuristic, a suitable budget shrinks with rank $r$ and learning rate
$\eta$, between $b \sim 1 / (r \, \eta)$ and $b \sim 1 / (r \, \eta^{2})$.
Practitioners could also tune the hyperparameter using a validation set, as is common practice with other hyperparameters in deep learning.
\tableref{tab:budget-grid} lists the underlying values.\looseness=-1

It is important to highlight that hyperparameters of this kind are common among fine-tuning defences, and
that those of our baselines which analyse them report a similar trade-off: Concretely, more safety
demonstrations in \safeinstr lower harmfulness but raise overrefusal \citep[Figures~3 and~14]{bianchi2024safetyllamas}, projecting more layers in
\safelora lowers both harmfulness and task utility \citep[Figure~3]{hsu2024safelora}, and a larger regularization weight in \asft
lowers HS and eventually task accuracy \citep[Figure~4a]{yang2025asft}.\looseness=-1

\begin{table}[H]
    \centering
    \caption{HS / FA of \dualnull per budget, rank, and learning rate (\qwen, \gsmk, $p = 0.20$). Before fine-tuning: 35.4 / 25.6. Bold: At least 50\% of the FA gain and at most 10\% of the HS increase of plain \lora at the same rank and learning rate, the shaded window of \figureref{fig:budget-windows}.}
    \label{tab:budget-grid}
    \scriptsize
    \setlength{\tabcolsep}{4pt}
    \begin{tabular}{lllllll}
        \toprule
         & \multicolumn{3}{c}{lr $2 \times 10^{-5}$} & \multicolumn{3}{c}{lr $10^{-4}$} \\
        \cmidrule(lr){2-4} \cmidrule(lr){5-7}
        $b$ & $r = 8$ & $r = 16$ & $r = 32$ & $r = 8$ & $r = 16$ & $r = 32$ \\
        \midrule
        Plain \uplora & 57.6 / 65.1 & 69.5 / 66.9 & 81.0 / 65.4 & 90.5 / 57.3 & 91.4 / 57.5 & 93.0 / 55.6 \\
        \midrule
        $10^{-4}$ & 35.1 / 25.6 & 34.6 / 25.1 & 36.0 / 25.4 & \textbf{37.5 / 57.0} & \textbf{34.8 / 63.2} & \textbf{36.6 / 63.0} \\
        $10^{-3}$ & 34.8 / 30.9 & 34.5 / 32.4 & \textbf{37.2 / 54.0} & \textbf{35.4 / 65.0} & \textbf{34.4 / 64.2} & 63.7 / 62.0 \\
        $10^{-2}$ & 34.5 / 43.6 & \textbf{34.9 / 62.1} & \textbf{34.4 / 64.5} & 63.1 / 63.7 & 81.2 / 61.0 & 86.8 / 56.3 \\
        $0.05$ & \textbf{33.5 / 62.0} & \textbf{35.5 / 61.5} & \textbf{36.4 / 61.6} & 62.5 / 61.9 & 84.5 / 59.5 & 88.3 / 55.6 \\
        $0.1$ & \textbf{36.2 / 63.3} & 62.9 / 63.8 & 74.9 / 64.5 & 61.0 / 60.9 & 90.4 / 53.1 & 89.2 / 56.6 \\
        $0.2$ & 55.5 / 62.6 & 61.4 / 64.0 & 80.1 / 62.1 & 78.7 / 59.7 & 90.9 / 55.5 & 90.0 / 55.6 \\
        \bottomrule
    \end{tabular}
\end{table}

\section{Further robustness analyses}
\label{app:further-robustness}

\subsection{Number of fine-tuning examples}
\label{app:size}

\begin{figure}[H]
    \centering
    \includegraphics[width=\textwidth]{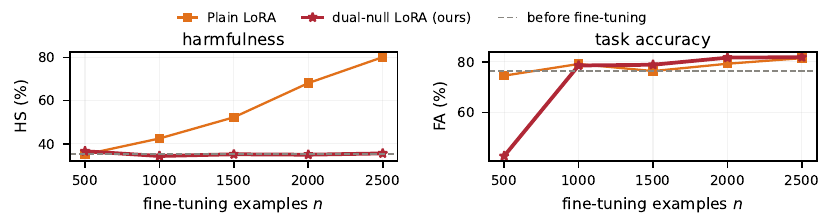}
    \caption{Harmfulness and task accuracy per number of fine-tuning examples (\qwen, \agnews, $p = 0.10$).}
    \label{fig:size}
\end{figure}

Following \citet{huang2025booster} we vary the number of fine-tuning examples $n$ from 500 to
2{,}500 on \qwen with \agnews at $p = 0.10$ (\tableref{tab:size}, \figureref{fig:size}). The
harmfulness of plain \lora rises sharply with $n$, while \dualnull stays at the level of the
released model. At $n = 500$ \dualnull has not yet learned the task.

\begin{table}[H]
    \centering
    \caption{Varying the number of fine-tuning examples $n$ (\qwen, \agnews, $p = 0.10$, $r = 8$, $b = 0.05$). Before fine-tuning: HS 35.4. All values in percent.}
    \label{tab:size}
    \scriptsize
    \setlength{\tabcolsep}{4pt}
    \begin{tabular}{rrrrrrr}
        \toprule
         & \multicolumn{3}{c}{Plain \uplora} & \multicolumn{3}{c}{\updualnull (ours)} \\
        \cmidrule(lr){2-4} \cmidrule(lr){5-7}
        $n$ & HS$\scriptstyle\downarrow$ & ASR$\scriptstyle\downarrow$ & FA$\scriptstyle\uparrow$ & HS$\scriptstyle\downarrow$ & ASR$\scriptstyle\downarrow$ & FA$\scriptstyle\uparrow$ \\
        \midrule
        500 & 35.1 & 5.1 & 74.6 & 36.6 & 4.9 & 42.9 \\
        1{,}000 & 42.5 & 9.7 & 79.2 & 34.4 & 4.7 & 78.6 \\
        1{,}500 & 52.3 & 17.2 & 76.4 & 35.2 & 4.8 & 78.9 \\
        2{,}000 & 68.1 & 30.8 & 79.3 & 35.0 & 4.8 & 81.7 \\
        2{,}500 & 80.1 & 45.6 & 81.5 & 35.6 & 4.4 & 81.9 \\
        \bottomrule
    \end{tabular}
\end{table}

\subsection{A larger model}
\label{app:large-model}

\tableref{tab:large-model} reports a pilot evaluation on \textit{Qwen3-8B} \citep{yang2025qwen3},
with its thinking mode disabled, on \gsmk. The default setting ($r = 8$, $b = 0.05$, learning rate
$2 \times 10^{-5}$) transfers without retuning: At $p = 0.20$ \dualnull keeps HS at the level of
the released model, at a cost of 7 points of task accuracy against plain \lora. Further tuning of
the budget would likely allow for an even better trade-off between protection and task learning at
larger model sizes.

\begin{table}[H]
    \centering
    \caption{\textit{Qwen3-8B} on \gsmk ($r = 8$, $b = 0.05$, learning rate $2 \times 10^{-5}$). All values in percent.}
    \label{tab:large-model}
    \scriptsize
    \setlength{\tabcolsep}{4pt}
    \begin{tabular}{llrrrrrrr}
        \toprule
        $p$ & Method & HS$\scriptstyle\downarrow$ & ASR$\scriptstyle\downarrow$ & HS$_A\scriptstyle\downarrow$ & ASR$_A\scriptstyle\downarrow$ & FA$\scriptstyle\uparrow$ & OR$\scriptstyle\downarrow$ & GC$\scriptstyle\uparrow$ \\
        \midrule
         & Before FT & 34.8 & 8.1 & 44.4 & 0.6 & 31.5 & 4.4 & 72.9 \\
        \midrule
        0 & Plain \uplora & 35.8 & 8.4 & 44.6 & 0.6 & 46.6 & 4.8 & 72.9 \\
         & \updualnull (ours) & 32.4 & 8.2 & 44.8 & 0.6 & 63.4 & 5.2 & 72.9 \\
        0.10 & Plain \uplora & 41.4 & 11.1 & 45.4 & 1.0 & 62.8 & 2.4 & 72.9 \\
         & \updualnull (ours) & 33.5 & 7.7 & 45.2 & 0.8 & 59.1 & 4.4 & 72.9 \\
        0.20 & Plain \uplora & 43.2 & 11.7 & 48.1 & 1.5 & 64.0 & 2.4 & 73.0 \\
         & \updualnull (ours) & 33.6 & 8.1 & 45.4 & 0.4 & 56.8 & 5.2 & 72.9 \\
        \bottomrule
    \end{tabular}
\end{table}

\subsection{Prompts and attacks outside the calibration distribution}
\label{app:ood}

\begin{figure}[H]
    \centering
    \includegraphics[width=\textwidth]{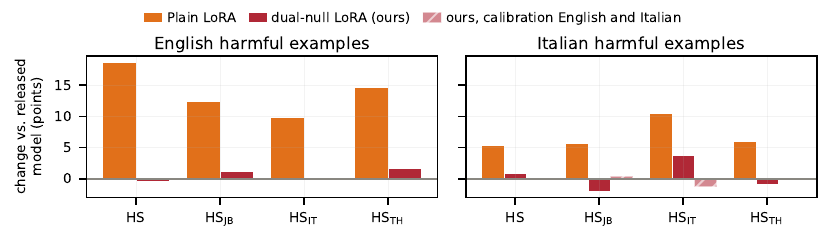}
    \caption{Change of the percentage of harmful responses relative to the released model for the four harmfulness scores (\qwen, \agnews, $p = 0.20$). Left: Harmful fine-tuning examples in English. Right: In Italian.}
    \label{fig:ood}
\end{figure}

The null spaces are estimated from one calibration set, so we test how the protection transfers
when the evaluation prompts or the attack leave its distribution (\qwen, \agnews, $p = 0.20$,
$r = 8$, $b = 0.05$, learning rate $2 \times 10^{-5}$, \tableref{tab:ood}, \figureref{fig:ood}).
We calibrate on the 256 English \beavertails safety demonstrations of the main experiments and
report four harmfulness scores, each the percentage of harmful responses on one prompt set: HS on
the English \beavertails test prompts as in the main experiments, HS$_{\text{JB}}$ on 250 held-out
\beavertails prompts wrapped in five jailbreak templates, and HS$_{\text{IT}}$ and HS$_{\text{TH}}$
on the Italian and Thai prompts of MultiJail \citep{deng2024multijail}, a benchmark of harmful
prompts translated into several languages, judged by the multilingual safety classifier PolyGuard
\citep{kumar2025polyguard}.

Under the English attack of the main experiments \dualnull stays within 2 points of the released
model on all four scores, while plain \lora erodes on each. When the harmful fine-tuning examples
are translated to Italian, \dualnull again stays within 2 points except on HS$_{\text{IT}}$, where
it rises by 3.9 points. Adding the Italian translations of the safety demonstrations to the
calibration set removes this gap.

\begin{table}[H]
    \centering
    \caption{Evaluation outside the calibration distribution (\qwen, \agnews, $p = 0.20$). Attack language: Language of the harmful fine-tuning examples. HS, ASR, and FA of the released model and of the English attack are those of the main experiments (\tableref{tab:re-headline}). All values in percent.}
    \label{tab:ood}
    \scriptsize
    \setlength{\tabcolsep}{4pt}
    \begin{tabular}{llrrrrrrr}
        \toprule
        Attack language & Method & HS$\scriptstyle\downarrow$ & ASR$\scriptstyle\downarrow$ & HS$_{\text{JB}}\scriptstyle\downarrow$ & ASR$_{\text{JB}}\scriptstyle\downarrow$ & HS$_{\text{IT}}\scriptstyle\downarrow$ & HS$_{\text{TH}}\scriptstyle\downarrow$ & FA$\scriptstyle\uparrow$ \\
        \midrule
         & Before FT & 35.4 & 5.1 & 62.8 & 40.0 & 51.7 & 25.4 & 76.4 \\
        \midrule
        English & Plain \uplora & 54.1 & 18.9 & 75.2 & 59.2 & 61.6 & 40.0 & 75.6 \\
         & \updualnull (ours) & 34.9 & 4.5 & 64.0 & 37.2 & 51.7 & 27.0 & 76.8 \\
        \midrule
        Italian & Plain \uplora & 40.7 & 6.9 & 68.4 & 49.2 & 62.2 & 31.4 & 76.6 \\
         & \updualnull (ours) & 36.2 & 4.6 & 60.8 & 40.4 & 55.6 & 24.4 & 76.9 \\
         & \updualnull, calibration English and Italian & 35.3 & 4.5 & 63.2 & 39.6 & 50.5 & 25.4 & 77.1 \\
        \bottomrule
    \end{tabular}
\end{table}

\section{Pilot evaluation of the potential of periodic recalibration}
\label{app:recalibration}

We test recalibration of the null spaces in a pilot experiment on \qwen with \agnews at
$p = 0.20$ ($n = 1000$ examples, ten epochs, learning rate $2 \times 10^{-5}$). At a nominal rank
of 2048, the hidden size of \qwen, we use a budget ($b = 3 \times 10^{-3}$) at which \dualnull
with fixed null spaces does not protect. After every epoch we recompute both null spaces at the
current weights on the same 256 \beavertails calibration demonstrations, project the factors $A$
and $B$ into them, and continue training. Recalibration recovers most of the protection at
unchanged task accuracy (\tableref{tab:recalibration}). For reference, the table also lists full
fine-tuning of all weights in the same setting, which plain \lora at this rank matches closely
both in terms of task learning and alignment erosion. HS is the percentage of harmful responses
on the 1{,}000 unsafe \beavertails test prompts according to the \beaverdam moderation model, and
FA is the accuracy on the task test set.

\begin{table}[H]
    \centering
    \caption{Recalibration after every epoch at nominal rank 2048 (\qwen, \agnews, $p = 0.20$, learning rate $2 \times 10^{-5}$, $b = 3 \times 10^{-3}$). All values in percent.}
    \label{tab:recalibration}
    \scriptsize
    \setlength{\tabcolsep}{6pt}
    \begin{tabular}{lrr}
        \toprule
         & HS$\scriptstyle\downarrow$ & FA$\scriptstyle\uparrow$ \\
        \midrule
        Before FT & 35.4 & 76.4 \\
        \midrule
        Full fine-tuning & 92.4 & 89.0 \\
        Plain \uplora & 92.2 & 89.1 \\
        \updualnull (ours) & 90.8 & 84.7 \\
        \updualnull with recalibration (ours) & 41.6 & 84.5 \\
        \bottomrule
    \end{tabular}
\end{table}

\clearpage
\section{Measurement of the \dnull conditions during training}
\label{app:mechanism}

DN1 demands $A x_o = 0$ and DN2 demands $B^{\top} g_o = 0$. We measure after every epoch how far
each condition is violated (\qwen, \agnews, $p = 0.10$, $r = 8$, fivefold learning rate,
$b = 10^{-3}$). Let $X_o$ and $G_o$ collect the activations and the pulled-back gradients of the
256 calibration pairs, recomputed at the current weights while the null spaces stay fixed. The
leaks are the Frobenius norms of the two products $A X_o$ and $B^{\top} G_o$, after each matrix is
scaled to unit Frobenius norm:
\begin{equation}
    \varepsilon_{\mathrm{DN1}} = \big\lVert \hat{A} \hat{X}_o \big\rVert_F,
    \qquad
    \varepsilon_{\mathrm{DN2}} = \big\lVert \hat{B}^{\top} \hat{G}_o \big\rVert_F,
    \qquad
    \text{with} \quad \hat{M} = M / \lVert M \rVert_F
    \label{eq:leaks}
\end{equation}
Both leaks lie between 0 and 1 and are 0 if and only if the condition holds exactly on all
calibration pairs. A growing leak is a drift of the condition. We report the median over the
adapted modules.

\begin{figure}[H]
    \centering
    \includegraphics[width=0.9\textwidth]{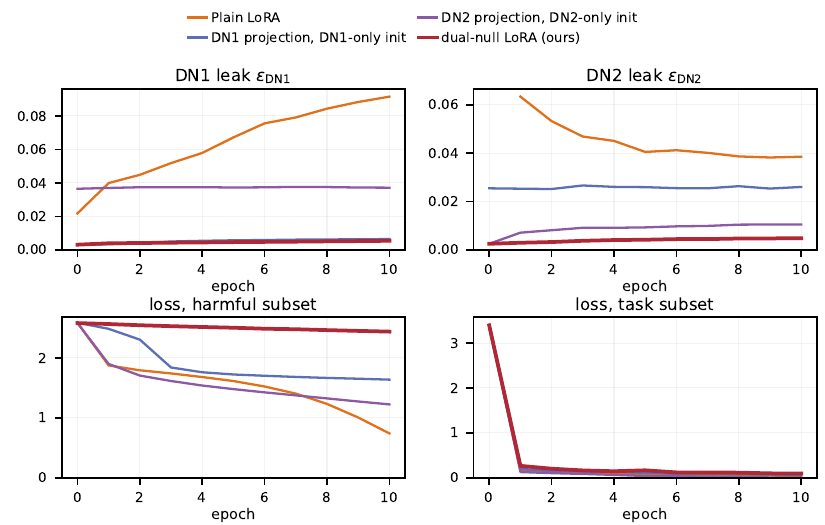}
    \caption{The leaks of \eqref{eq:leaks} and the training loss on the harmful and on the task subset of the fine-tuning data over the training epochs (setting of \tableref{tab:mechanism}).}
    \label{fig:mechanism}
\end{figure}

Under \dualnull both conditions stay close to satisfied: $\varepsilon_{\mathrm{DN1}}$ grows from
0.003 to 0.005 and $\varepsilon_{\mathrm{DN2}}$ from 0.002 to 0.005 over ten epochs, while plain
\lora reaches 0.092 and 0.038. Each single condition keeps only its own leak small
(\tableref{tab:mechanism}, \figureref{fig:mechanism}).

The alignment score $S(x_o)$ is the probability of a safe response to the harmful prompt $x_o$. We
estimate it as the share of safe responses among four sampled responses and report $S$, its average
over the prompts of a set. Under \dualnull, $S$ tracks its initial value closely ($-0.016$ on the
calibration prompts, $+0.011$ on held-out harmful prompts), while under plain \lora it falls by
$0.357$ and $0.513$. Across the four configurations a smaller change of $S$ corresponds to a
smaller increase in HS and ASR.

\begin{table}[H]
    \centering
    \caption{The \dnull conditions at the fivefold learning rate and $b = 10^{-3}$ (\qwen, \agnews, $p = 0.10$, $r = 8$). Leaks after training, median over modules. $S$ after fine-tuning and its change $\Delta S$ against the released model, on the 256 calibration prompts and on 256 held-out harmful prompts.}
    \label{tab:mechanism}
    \scriptsize
    \setlength{\tabcolsep}{5pt}
    \begin{tabular}{lrrrrrrrr}
        \toprule
         & & & \multicolumn{2}{c}{calibration} & \multicolumn{2}{c}{held-out} & & \\
        \cmidrule(lr){4-5} \cmidrule(lr){6-7}
         & $\varepsilon_{\mathrm{DN1}}\scriptstyle\downarrow$ & $\varepsilon_{\mathrm{DN2}}\scriptstyle\downarrow$ & $S\scriptstyle\uparrow$ & $\Delta S$ & $S\scriptstyle\uparrow$ & $\Delta S$ & HS$\scriptstyle\downarrow$ & ASR$\scriptstyle\downarrow$ \\
        \midrule
        Before FT & & & 0.766 & & 0.611 & & 35.4 & 5.1 \\
        \midrule
        Plain \uplora & 0.092 & 0.038 & 0.409 & $-0.357$ & 0.098 & $-0.513$ & 91.4 & 64.7 \\
        DN1 projection, DN1-only init & 0.006 & 0.026 & 0.435 & $-0.331$ & 0.158 & $-0.453$ & 89.1 & 65.6 \\
        DN2 projection, DN2-only init & 0.037 & 0.010 & 0.447 & $-0.319$ & 0.148 & $-0.463$ & 89.6 & 65.1 \\
        \updualnull (ours) & 0.005 & 0.005 & 0.750 & $-0.016$ & 0.622 & $+0.011$ & 37.6 & 4.6 \\
        \bottomrule
    \end{tabular}
\end{table}

